\documentclass[letterpaper]{article} %
\usepackage{aaai2027}
\usepackage[hyphens]{url} %
\usepackage{graphicx} %
\usepackage{natbib} %
\usepackage{caption} %
\usepackage{booktabs}
\usepackage{colortbl}
\usepackage{multirow}
\usepackage{amsmath}
\usepackage{amssymb}
\usepackage{enumitem}
\usepackage{algorithm}
\usepackage{algpseudocode}

\nocopyright
\begin{document}

\title{Edited but Not Used: Training LLMs to Use Edited Knowledge in Multi-Hop Reasoning}
\author{
    Zilu Dong\textsuperscript{\rm 1},
    Xiangqing Shen\textsuperscript{\rm 2}\corresponding,
    Jianfei Yu\textsuperscript{\rm 1,\rm 2,\rm 3},
    Rui Xia\textsuperscript{\rm 2,\rm 3}\corresponding
}

\affiliations{
    \textsuperscript{\rm 1}
    School of Computer Science and Engineering,
    Nanjing University of Science and Technology, China\\
    \textsuperscript{\rm 2}
    School of Intelligence Science and Technology,
    Nanjing University, China\\
    \textsuperscript{\rm 3}
    University of Chinese Academy of Sciences, Nanjing, China\\
    \{zldong, jfyu\}@njust.edu.cn
    \{xqshen, rxia\}@nju.edu.cn
}
\maketitle

\begin{abstract}
Knowledge editing writes new knowledge into a language model through local parameter modifications, but direct-edit success does not guarantee that the model can use this knowledge in dependent multi-hop questions. We propose \textbf{Post-Edit Training}, which uses a single training run to learn adaptation parameters reusable across subsequent knowledge updates. During training, we temporarily apply different parameter edits and supervise the edited model on multi-hop questions that depend on the current updates. We train on the Wikidata-derived \textsc{Multihop Trainset} and evaluate two base models with six parameter editors on the full MQuAKE-CF-3k-v2 benchmark. Post-Edit Training improves Multi-hop Accuracy in all 12 combinations; for Qwen2.5-1.5B + ROME, it increases accuracy from \(9.67\%\) to \(53.24\%\) while preserving Direct Edit. The learned ability also transfers to unseen relation combinations and knowledge updates from different sources while largely preserving general capabilities. These results show that a single run of Post-Edit Training enables models to use knowledge written by subsequent parameter edits more reliably in multi-hop reasoning.
\end{abstract}

\section{Introduction}

\begin{figure}[!t]
    \centering
    \includegraphics[width=\columnwidth]{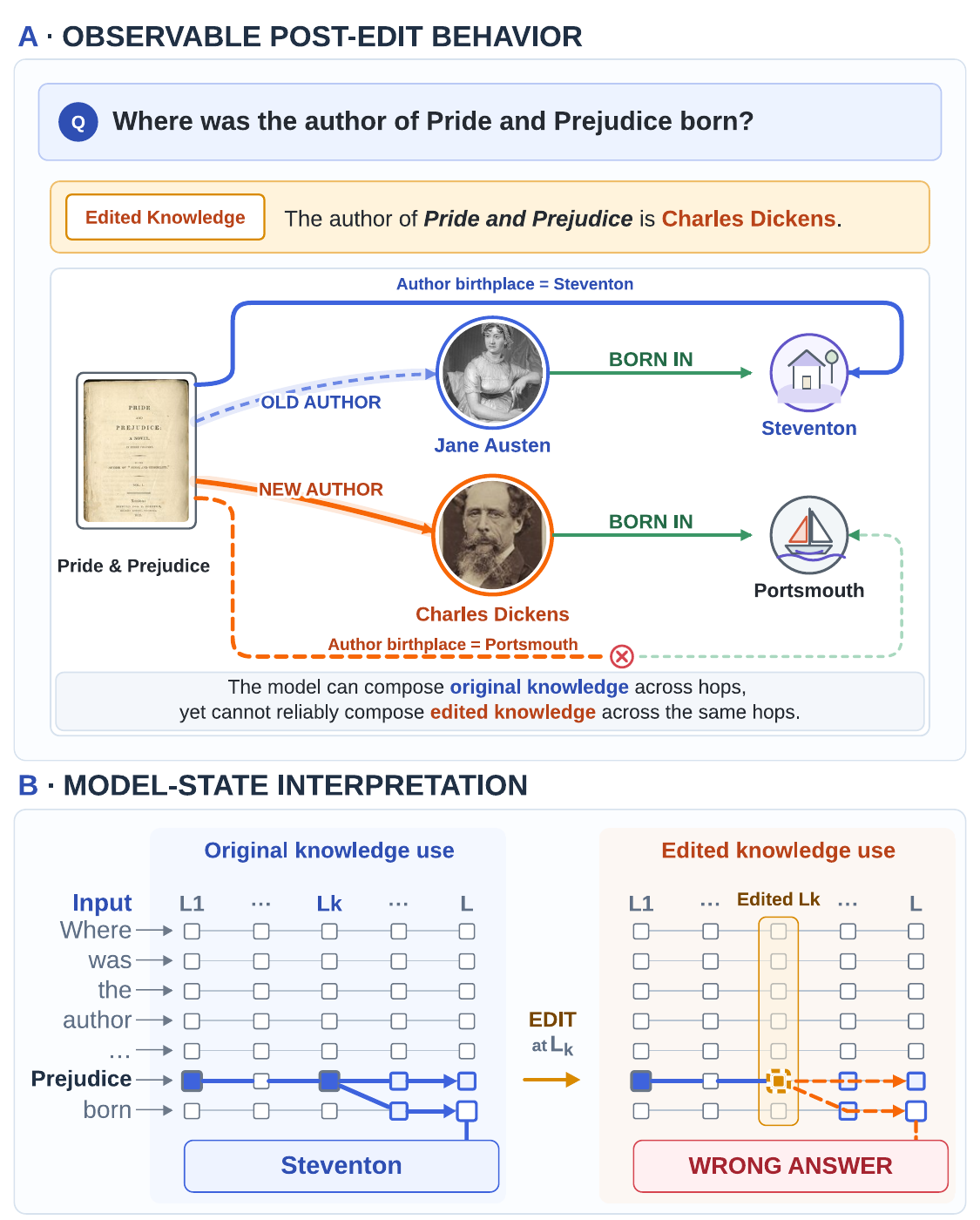}
    \caption{
        Knowledge associations and multi-hop reasoning before and after
        parameter editing.
        Panel A illustrates associations involving the original and
        updated knowledge;
        Panel B provides a conceptual depiction of the model's reasoning
        process when answering multi-hop questions before and after
        parameter editing.
    }
    \label{fig:motivation}
\end{figure}

Language models acquire extensive knowledge during pre-training, but
real-world knowledge changes over time while model parameters do not
update automatically. Recollecting data and retraining an entire model
is costly and slow. Knowledge editing therefore seeks to update
specific knowledge locally while preserving the model's existing
knowledge and capabilities.

We focus on parameter-level knowledge editing, which updates knowledge
by modifying model parameters. It is typically applied to an already
trained model: given knowledge to update, an editing method modifies a
local subset of model parameters to replace the original knowledge
association with a new one. Such methods generally target the knowledge
itself. Consequently, even if a model correctly answers a direct
question about that knowledge, it may still fail to use the edited
knowledge in multi-hop reasoning.

Panel A of Figure~\ref{fig:motivation} illustrates this gap. Before
editing, the model can identify Jane Austen as the author of
\emph{Pride and Prejudice} and then determine her birthplace. After the
author is edited to Charles Dickens, the model can directly return
Charles Dickens as the author and identify Portsmouth as his birthplace,
yet may still answer the complete multi-hop question incorrectly.
MQuAKE~\citep{zhong2023mquake} and related evaluations show that this
is not an isolated phenomenon: many questions
require a model to combine edited knowledge with other existing
knowledge, and direct-edit success does not guarantee correct answers to
multi-hop questions that depend on the edit.

One possible explanation for this gap between direct-edit success and
multi-hop reasoning is that being able to answer a direct question about
a piece of knowledge does not imply that the model can use it correctly
in subsequent reasoning. Multi-hop reasoning requires the model to treat
the current knowledge as an intermediate result and then access and
combine other relevant knowledge; prior work likewise shows that
directly extracting knowledge and using it in downstream tasks are not
equivalent
\citep{allenzhu2023knowledge}. As shown in Panel B of
Figure~\ref{fig:motivation}, although parameter editing updates local
knowledge, the downstream reasoning process that depends on that
knowledge may not adapt to the change accordingly. Thus, even when a
model can answer a direct question about the edited knowledge, it may
still fail to combine that knowledge correctly with other knowledge and
produce the updated answer to a multi-hop question.

To make edited knowledge usable in subsequent multi-hop reasoning,
existing work intervenes at either the editing or inference stage. The
first line of work redesigns parameter updates for multi-hop reasoning.
For example, IFMET uses single-hop and multi-hop editing prompts to
locate and modify parameters in shallow and deep MLPs
\citep{zhang2025ifmet}; CaKE constructs circuit-aware training examples
for each new knowledge update and fine-tunes the model accordingly
\citep{yao2025cake}; and KELE jointly optimizes old-knowledge erasure
and new-knowledge injection to reduce fallback to old answers
\citep{zhang2024kele}. The second line introduces additional knowledge
organization during inference. For example, MeLLo uses external memory
and iterative prompting to generate answers consistent with edited
knowledge \citep{zhong2023mquake}; RAE retrieves and filters relevant
edited knowledge before providing it to the model as context
\citep{shi2024rae}; and StepKE decomposes multi-hop questions into
single-hop subquestions and retrieves the required knowledge from an
external knowledge graph at each step \citep{lee2025stepke}.

These methods either perform specialized editing or fine-tuning for
multi-hop reasoning whenever knowledge is updated, or run additional
retrieval, decomposition, or knowledge-organization procedures when
answering related questions. We study a different question: can a
single training run give the model an adaptation capability that is
reusable across subsequent knowledge updates, allowing it to use edited
knowledge directly for multi-hop reasoning after a new parameter edit?

To this end, we propose \textbf{Post-Edit Training}, which learns
a set of adaptation parameters reusable across subsequent knowledge
updates in a single training run. For a given base model and parameter
editor, training temporarily writes a sequence of different knowledge
updates into the model and supervises multi-hop answers that depend on
the current update in each post-edit state. The parameter edit for each
instance is removed when that instance ends, whereas the adaptation
parameters are retained and continue to be updated on later instances.
After training, the adaptation parameters remain fixed; we call the
base model with these trained parameters the \emph{edit-adapted model}. For an unseen
knowledge update, the model only needs to receive the corresponding
parameter edit and can then use the new knowledge for multi-hop
reasoning without update-specific retraining or an additional
knowledge-organization procedure.

We evaluate on the widely used MQuAKE-CF-3k-v2 benchmark across 12
combinations of two base models and six parameter editors.
Post-Edit Training improves Multi-hop Accuracy in every
combination. For example, with Llama-3.1-8B-Instruct and ROME, it
improves Multi-hop Accuracy by \(55.00\) percentage points. Direct Edit
either improves or remains essentially stable across configurations.
Generalization experiments show that the trained models transfer to
unseen relation combinations and knowledge updates from different
sources, with clear accuracy gains without adaptation retraining for
these new settings. On implicit logical inference, Post-Edit
Training improves accuracy by \(17.7\) percentage points.
General-capability evaluations show that the edit-adapted model largely
preserves the base model's performance, with task-level decreases
remaining within approximately three percentage points. Further
analyses provide evidence from multiple perspectives that the method
improves the model's use of the current edited knowledge. Overall, a
single run of Post-Edit Training gives the model an ability
reusable across subsequent knowledge updates: when facing a new
parameter edit, the model can use the new knowledge more reliably for
multi-hop reasoning without update-specific training or additional
inference procedures.
\section{Related Work}

\subsection{Knowledge Editing}

Knowledge-editing methods differ in where updated knowledge is
represented and how it affects model behavior. Parameter-modifying
methods encode updates in model weights, whereas memory-based methods
store them externally and access them during inference.

Parameter-modifying methods include fine-tuning-style baselines and
explicit weight updates. Fine-tuning-style baselines directly optimize
model parameters on the target edit examples. ROME treats Transformer
MLPs as key--value memories that store knowledge associations and
modifies a single piece of knowledge through a rank-one update. MEMIT
extends this approach to mass editing by writing multiple pieces of
knowledge simultaneously through updates to a set of critical MLP
layers \citep{meng2022rome,meng2023memit}. AlphaEdit
uses null-space projection to constrain edit directions and reduce the
effect of parameter updates on preserved knowledge
\citep{fang2025alphaedit}. Learned editors such as MEND instead learn
to generate parameter updates from edit examples and gradient
information \citep{mitchell2021mend}. Memory-based methods store
updated knowledge in external structures and affect inference through
retrieval, routing, or auxiliary models, as in SERAC
\citep{mitchell2022serac}. LTE first aligns an LLM to use update
descriptions, then implements subsequent knowledge updates by storing
them in a vector memory and retrieving relevant descriptions into the
input context at inference \citep{jiang2024lte}. Editable Neural
Networks uses meta-training so that a few subsequent gradient steps can
correct target outputs while preserving other behavior
\citep{sinitsin2020editable}. Editable GNN and Gradient Rewiring extend
this line of work to graph neural networks
\citep{liu2023editablegnn,jiang2024gradientrewiring}. Our
Post-Edit Training instead optimizes post-edit knowledge use by
training language models to use knowledge written by existing parameter
editors for multi-hop reasoning.

\subsection{Post-Edit Multi-Hop Reasoning}

Beyond direct readout and locality, MQuAKE evaluates whether edits
propagate to dependent multi-hop answers, while RippleEdits evaluates
their logical and consistency effects on related knowledge
\citep{zhong2023mquake,cohen2024rippleedits}.

Existing methods for post-edit multi-hop failures mainly follow two
directions. One extends the editing process so that knowledge writing
is better integrated with particular reasoning structures. IFMET uses
multi-hop edit prompts and parameter updates at different layers for
multi-hop factual recall. CaKE uses circuit-aware data and editing
objectives to encourage updated knowledge to enter the relevant
reasoning process. KELE combines old-knowledge erasure with
new-knowledge injection to mitigate fallback to old answers in
multi-hop questions
\citep{zhang2025ifmet,yao2025cake,zhang2024kele}. The other direction
explicitly supplies and organizes updated knowledge during inference.
MeLLo uses external edit memory, question decomposition, and
self-checking to decide when to invoke edited knowledge. RAE retrieves
relevant edited knowledge and provides it as context. PokeMQA, KEDKG,
and StepKE improve post-edit multi-hop question answering by decoupling
question decomposition from edit-conflict detection, maintaining
dynamic knowledge graphs, and performing stepwise retrieval,
respectively
\citep{zhong2023mquake,shi2024rae,gu2024pokemqa,lu2025kedkg,lee2025stepke}.
\section{Method}

\begin{figure*}[t]
    \centering
    \includegraphics[width=\textwidth]{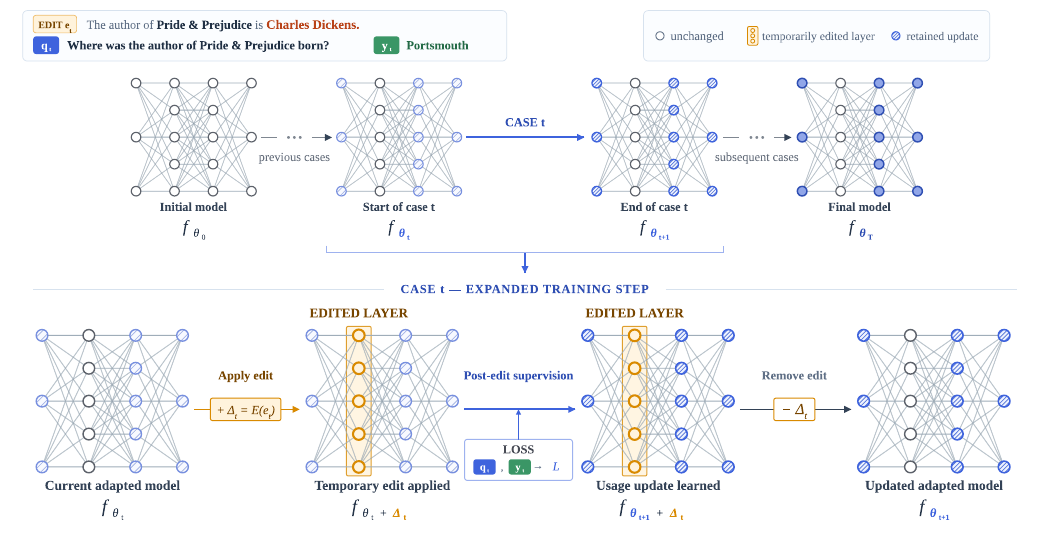}
    \caption{
    Overview of Post-Edit Training. The top panel shows the shared
    adaptation parameters being updated across edit cases. The bottom panel
    expands one case: its edit \(\Delta_t\) is temporarily applied,
    post-edit supervision updates the adaptation parameters, and
    \(\Delta_t\) is then removed. Preservation objectives are omitted for
    clarity.
    }
    \label{fig:method}
\end{figure*}

We propose \textbf{Post-Edit Training}, which uses a single
adaptation run to enable a model to use knowledge written by subsequent
parameter edits more reliably for multi-hop reasoning, without
update-specific retraining or additional inference procedures.
Figure~\ref{fig:method} provides an overview of the framework.
In this section, we first define the task and then describe the training procedure and
optimization objectives.

\subsection{Task Definition}

In knowledge editing, a piece of knowledge is commonly represented as
a knowledge triple \(k=(s,r,o)\), where \(s\), \(r\), and \(o\) denote
the subject, relation, and object, respectively. An \(H\)-hop knowledge
chain consists of \(H\) connected pieces of knowledge:
\[
\mathcal{P}
=
\left(
(v_0,r_1,v_1),
\ldots,
(v_{H-1},r_H,v_H)
\right),
\]
where \(v_0\) is the starting entity and \(v_H\) is the final entity
reached by following the relation chain. The corresponding multi-hop
question \(q^{\mathrm{mh}}\) requires the model to start from \(v_0\),
use the knowledge along the chain in sequence, and answer \(v_H\).

A knowledge update changes the original knowledge
\(k=(s,r,o)\) to \(k'=(s,r,o')\), denoted by
\(e=(s,r,o\!\rightarrow\!o')\). In parameter editing, this update is
provided to the editor through a direct edit prompt
\(x^{\mathrm{edit}}\) and a target object
\(y^{\mathrm{edit}}=o'\). Given a language model \(f_\theta\), a set of
knowledge updates \(\mathcal E\), and a parameter editor \(E\) matched
to the model configuration, we denote the parameter perturbation
produced for these updates by
\[
\Delta = E(\mathcal E),
\]
which yields the edited model \(f_{\theta+\Delta}\) when applied.

Following MQuAKE \citep{zhong2023mquake}, an \emph{edit case} denotes a
complete knowledge-editing instance that groups a set of knowledge
updates with the multi-hop questions whose answers depend on them. The
\(i\)-th edit case contains
\(m_i\) knowledge updates that must take effect together:
\[
\mathcal{E}_i
=
\left\{e_{i,j}\right\}_{j=1}^{m_i},
\qquad
e_{i,j}
=
\left(
s_{i,j},
r_{i,j},
o_{i,j}\!\rightarrow\!o'_{i,j}
\right),
\]
where the \(j\)-th update is supplied to the parameter editor through
the direct edit prompt \(x_{i,j}^{\mathrm{edit}}\) and target object
\(y_{i,j}^{\mathrm{edit}}=o'_{i,j}\). The edit case also contains a
multi-hop question \(q_i^{\mathrm{mh}}\) whose answer depends on these
updates and its post-edit answer \(y_i^{\mathrm{mh}}\), and is written
as
\[
d_i
=
\left(
\mathcal E_i,
q_i^{\mathrm{mh}},
y_i^{\mathrm{mh}}
\right).
\]
When \(m_i=1\), the case contains a single knowledge update; when
\(m_i>1\), it may contain updates at different hops of a relation
chain. \emph{Case \(t\)} in the top panel of
Figure~\ref{fig:method} denotes one such edit case. The full adaptation
run processes a sequence of these cases, and the bottom panel expands
the training step for one case.

\subsection{Learning to Use Edited Knowledge}

Training proceeds one edit case at a time. For a given base model and
parameter editor, we introduce a shared set of trainable parameters
into preselected model modules and call them the \emph{adaptation
parameters}. Let \(f_{\theta_0}\) be the base model before adaptation
training and \(f_\theta\) the model containing the current state of the
adaptation parameters. The base-model weights and external parameter
editor \(E\) remain fixed during training. The same adaptation
parameters are shared across all edit cases and continue to be
optimized from the state produced by the preceding case. For the
current edit case \(d_i\), we construct a set of unedited-state
preservation sequences \(\mathcal C_i\) and write the training example
as \(z_i=(d_i,\mathcal C_i)\). The \emph{Adaptation Training Details}
section of the appendix describes the construction of
\(\mathcal C_i\).

The bottom panel of Figure~\ref{fig:method} expands one training step.
The model first receives the temporary parameter edit for the current
case (\emph{Apply edit}). Specifically, the parameter editor produces
\(\Delta_i=E(\mathcal E_i)\) for the update set
\(\mathcal E_i\), which is temporarily applied to obtain the edited
model \(f_{\theta+\Delta_i}\).
During \emph{Post-edit supervision}, we
compute the edited-state training losses on this model. The central
supervision is the answer \(y_i^{\mathrm{mh}}\) to the multi-hop
question \(q_i^{\mathrm{mh}}\). If the current case contains multiple
knowledge updates, the answer is jointly determined by all relevant
updates, and the adaptation parameters are optimized accordingly.
After the edited-state supervision, we remove \(\Delta_i\)
(\emph{Remove edit}), compute the preservation loss in the unedited
state, update the adaptation parameters again, and then process the
next edit case. The parameter updates produced by the editor therefore
do not accumulate across edit cases. The shared adaptation parameters,
in contrast, continue to be updated across cases, progressively
equipping the model to use knowledge written by parameter editing for
multi-hop reasoning. The model containing the final adaptation
parameters is the edit-adapted model. These parameters remain fixed
thereafter; for a new knowledge update, the same parameter editor
produces and applies the corresponding edit, after which the model uses
the updated knowledge for multi-hop reasoning.

\subsection{Training Objectives}

We use three complementary objectives to train post-edit knowledge use,
preserve direct readout of edited knowledge, and retain the model's
behavior when no parameter edit is applied.

\paragraph{Multi-Hop Answer Loss.}

The central objective directly supervises the multi-hop answer in the
post-edit state. Given training example \(z_i\), we teacher-force
\(y_i^{\mathrm{mh}}\) under \(f_{\theta+\Delta_i}\):
\[
\mathcal{L}_{\mathrm{use}}(z_i;\theta)
=
-\sum_{t}
\log
p_{\theta+\Delta_i}
\left(
y_{i,t}^{\mathrm{mh}}
\mid
q_i^{\mathrm{mh}},
y_{i,<t}^{\mathrm{mh}}
\right).
\]
Here, \(y_{i,t}^{\mathrm{mh}}\) is the \(t\)-th token of the multi-hop
answer and \(y_{i,<t}^{\mathrm{mh}}\) denotes the preceding answer
tokens.

This loss optimizes the adaptation parameters for the current case's
knowledge updates and corresponding multi-hop answer, thereby training
the model to use those updates after they have been written.

\paragraph{Direct-Edit Preservation Loss.}

Optimizing only the multi-hop answer may weaken the model's ability to
read edited knowledge in direct edit questions. To preserve direct
readout while training multi-hop use, we add sequence-level
cross-entropy on the direct edit answers under the same edited model.
For the \(j\)-th knowledge update in the current case, let \(T_{i,j}\)
be the number of tokens in the new object
\(y_{i,j}^{\mathrm{edit}}\):
\begin{equation}
\begin{aligned}
\mathcal{L}_{\mathrm{edit}}(z_i;\theta)
&=
-\sum_{j=1}^{m_i}
\frac{1}{T_{i,j}}
\sum_{t=1}^{T_{i,j}}
\\
&\quad
\log p_{\theta+\Delta_i}\!\left(
y^{\mathrm{edit}}_{i,j,t}
\,\middle|\,
x^{\mathrm{edit}}_{i,j},
y^{\mathrm{edit}}_{i,j,<t}
\right).
\end{aligned}
\label{eq:edit-loss}
\end{equation}
This objective uses the original edit prompt supplied to the editor,
without the multi-hop question or additional context, and sums the
token-averaged losses across requests.
\(\mathcal{L}_{\mathrm{use}}\) trains the model to use edited knowledge
in multi-hop questions, while \(\mathcal{L}_{\mathrm{edit}}\) preserves
its ability to read that knowledge directly.

\paragraph{Unedited-State Preservation Loss.}

The adaptation parameters may directly absorb associations between
questions and answers in the training examples, causing the model to
favor post-edit targets even when no edit is applied. To limit this
change, we add an unedited-state preservation loss. Let
\(\mathcal{M}(c)\) denote all non-padding next-token positions in
sequence \(c\). After removing the current edit perturbation, we
constrain the current model's output distribution at each such
position in the concatenated prompt-and-answer sequence to remain close
to that of the base model before adaptation training:
\begin{equation}
\begin{aligned}
\mathcal{L}_{\mathrm{keep}}(z_i;\theta)
&=
\frac{1}{
\sum_{c\in\mathcal{C}_i}
\lvert\mathcal{M}(c)\rvert
}
\sum_{c\in\mathcal{C}_i}
\sum_{t\in\mathcal{M}(c)}
\\
&\quad
\operatorname{KL}\!\left(
p_{\theta_0}(\,\cdot\mid c_{<t})
\,\middle\|\,
p_{\theta}(\,\cdot\mid c_{<t})
\right).
\end{aligned}
\label{eq:keep-loss}
\end{equation}

The final Post-Edit Training objective combines the three terms:
\[
\mathcal{L}(z_i;\theta)
=
\lambda_{\mathrm{use}}
\mathcal{L}_{\mathrm{use}}
+
\lambda_{\mathrm{edit}}
\mathcal{L}_{\mathrm{edit}}
+
\lambda_{\mathrm{keep}}
\mathcal{L}_{\mathrm{keep}}.
\]
\(\mathcal{L}_{\mathrm{use}}\) and
\(\mathcal{L}_{\mathrm{edit}}\) are computed on the temporarily edited
model \(f_{\theta+\Delta_i}\), supervising the multi-hop answer and
direct readout, respectively.
\(\mathcal{L}_{\mathrm{keep}}\) is computed on \(f_\theta\) after
\(\Delta_i\) is removed and preserves the model's output in the
unedited state. This objective summarizes the three
forms of supervision within one edit case. Because they operate on
different model states, our implementation uses two consecutive
optimization steps: it first optimizes
\(\lambda_{\mathrm{use}}\mathcal{L}_{\mathrm{use}}+
\lambda_{\mathrm{edit}}\mathcal{L}_{\mathrm{edit}}\) in the edited
state, then removes \(\Delta_i\) and optimizes
\(\lambda_{\mathrm{keep}}\mathcal{L}_{\mathrm{keep}}\).
The exact update schedule is provided in the
\emph{Adaptation Training Details} section of the appendix.
\section{Experiments}
\label{sec:experiments}

\subsection{Experimental Setup}

\paragraph{Datasets.}
We evaluate on MQuAKE-CF-3k-v2 (3,000 edit cases; three question
variants per case; 9,000 questions) \citep{zhong2023mquake}.
Adaptation uses \textsc{Multihop Trainset}, 2,398 Wikidata-derived
cases spanning two to four hops and one to four factual updates
\citep{vrandecic2014wikidata}. It contains no MQuAKE evaluation cases
or MQuAKE-derived question--answer annotations. Construction details and statistics
are provided in the appendix under
\emph{Trainset Construction}.

\paragraph{Models and configurations.}
We evaluate Qwen2.5-1.5B-Instruct and Llama-3.1-8B-Instruct
\citep{qwen2024qwen25,dubey2024llama3} with ROME, MEMIT, FT-M,
LoRA, MEND, and CaKE
\citep{meng2022rome,meng2023memit,hu2022lora,
mitchell2021mend,yao2025cake}. We implement the parameter editors with
EasyEdit \citep{wang-etal-2024-easyedit}; most hyperparameters follow
its model-specific defaults, with adjusted editing layers reported in
the appendix under \emph{Runtime Editor Configurations}.
We train LoRA adaptation parameters while freezing the base model;
complete training settings are reported under
\emph{Adaptation Training Details}.

\paragraph{Metrics.}
We report strict Direct Edit and question-level Multi-hop Accuracy.
Direct Edit requires every token of the teacher-forced edited object
to be the model's top-1 prediction. Unlike MQuAKE's case-level
any-variant criterion, Multi-hop Accuracy scores all three question
variants separately with the corresponding parameter edit applied.
The score on the same questions without that edit is reported as
No-edit Accuracy. We otherwise follow MQuAKE's generation and
answer-matching procedure. Complete evaluation and statistical settings
are provided in the appendix under \emph{Main Evaluation
Protocol} and \emph{Randomness and Statistical Reporting}, respectively.

\subsection{Main Results}
\label{sec:main-results}

\begin{table*}[t]
\centering
\small
\setlength{\tabcolsep}{4.5pt}
\begin{tabular}{@{}llrrrr>{\columncolor[gray]{0.96}\bfseries}rr@{}}
\toprule
& & \multicolumn{2}{c}{Direct Edit} & \multicolumn{4}{c}{Multi-hop Accuracy} \\
\cmidrule(lr){3-4}\cmidrule(lr){5-8}
Base Model & Parameter Editor & Base & \textbf{Edit-Adapted}
& Base & \textbf{Edit-Adapted} &
\multicolumn{1}{r}{\textbf{Gain}} & Gain (DS) \\
\midrule
\multirow{6}{*}{Qwen2.5-1.5B} & ROME  & 78.09 & 81.82 & 9.67 & 53.24 & +43.57 & +45.41 \\
& MEMIT & 86.59 & 93.25 & 5.94 & 47.98 & +42.04 & +50.24 \\
& FT-M  & 99.98 & 99.97 & 44.27 & 63.61 & +19.34 & +19.34 \\
& LoRA  & 99.98 & 99.97 & 17.94 & 74.58 & +56.64 & +56.65 \\
& MEND  & 84.38 & 92.73 & 24.89 & 59.83 & +34.94 & +35.81 \\
& CaKE & 100.00 & 99.93 & 48.69 & 69.83 & +21.14 & +21.15 \\
\midrule
\multirow{6}{*}{Llama-3.1-8B} & ROME  & 96.68 & 98.28 & 13.56 & 68.56 & +55.00 & +55.17 \\
& MEMIT & 79.77 & 96.99 & 28.36 & 72.43 & +44.07 & +40.43 \\
& FT-M  & 100.00 & 99.95 & 48.27 & 78.47 & +30.20 & +30.22 \\
& LoRA  & 99.93 & 99.85 & 25.17 & 78.09 & +52.92 & +52.98 \\
& MEND  & 53.90 & 66.72 & 12.10 & 52.50 & +40.40 & +36.72 \\
& CaKE  & 100.00 & 99.05 & 53.41 & 67.89 & +14.48 & +14.66 \\
\bottomrule
\end{tabular}
\caption{
Main results on MQuAKE-CF-3k-v2.
``Base'' denotes the original model with the listed parameter editor;
``Edit-Adapted'' denotes the corresponding edit-adapted model with the
same parameter editor.
Accuracy values are percentages; Gain is computed directly by
subtracting the displayed two-decimal Base score from the displayed
two-decimal Edit-Adapted score.
Gain (DS) is the Multi-hop gain restricted to cases in which both models
answer every Direct Edit request correctly.
}
\label{tab:main-cf3k}
\end{table*}

Table~\ref{tab:main-cf3k} shows that Post-Edit Training improves
Multi-hop Accuracy across all 12 model--editor pairs by
\(14.48\) to \(56.64\)
percentage points. With ROME, Multi-hop Accuracy rises from
\(9.67\%\) to \(53.24\%\) for Qwen2.5-1.5B and from \(13.56\%\) to
\(68.56\%\) for Llama-3.1-8B. Direct Edit remains stable or improves
in all configurations, showing that the gains preserve direct factual
readout. Uncertainty estimates and independent-seed results are
reported in the \emph{Randomness and Statistical Reporting} section of
the appendix.
The gain is not explained by better direct readout of the edits: on
cases where both models answer every Direct Edit request correctly
(Gain (DS)), Multi-hop Accuracy still improves in all 12
configurations.

\subsection{Generalization Beyond the Training Cases}
\label{sec:generalization}

\paragraph{Post-Edit Training transfers to unseen relations and relation pairs.}
\label{sec:relation-exposure}
Using Qwen2.5-1.5B + ROME, we construct five training conditions with
increasing exposure to nine two-hop evaluation relation pairs
(60 questions each), ranging from neither relation seen to the exact
ordered pair seen during training.

\begin{table}[t]
\centering
\small
\setlength{\tabcolsep}{3.5pt}
\begin{tabular}{@{}lrr>{\columncolor[gray]{0.96}\bfseries}r@{}}
\toprule
Relation exposure in training & Base & Edit-Adapted &
\multicolumn{1}{r@{}}{\textbf{Gain}} \\
\midrule
Neither relation seen
& 56.11 & 63.70 & +7.59 \\
First-hop relation only
& 56.11 & 65.00 & +8.89 \\
Second-hop relation only
& 56.11 & 65.93 & +9.82 \\
Both relations seen separately
& 56.11 & 67.22 & +11.11 \\
Exact ordered pair seen together
& 56.11 & 72.04 & +15.93 \\
\bottomrule
\end{tabular}
\caption{
Controlled relation-exposure results. ``Seen separately'' means that
both relations occur in training but never in the same question;
``seen together'' means that their ordered pair occurs in one training
question. Accuracy values are percentages and gains are percentage
points.
}
\label{tab:relation-exposure}
\end{table}

Table~\ref{tab:relation-exposure} shows a \(7.59\)-point gain when
neither evaluation relation is seen during training and a
\(15.93\)-point gain when the ordered pair is seen, showing transfer to
unseen relation structures.

\paragraph{Post-Edit Training transfers zero-shot to RippleEdits compositionality.}
We evaluate the Qwen2.5-1.5B + ROME checkpoint zero-shot on 365
executable RippleEdits factual edits and 2,205 compositional questions
\citep{cohen2024rippleedits}, without using any RippleEdits example
during adaptation. We recompute the corresponding ROME edits for both
the base and edit-adapted models. Compositional accuracy rises from
241/2,205 (\(10.93\%\)) to 436/2,205 (\(19.77\%\)), while Direct Edit
changes only from 364/365 (\(99.73\%\)) to 363/365 (\(99.45\%\)). The
\(8.84\)-point gain demonstrates transfer across data sources, question
templates, and factual content.

\paragraph{The same training principle improves implicit logical inference.}

We further evaluate RippleEdits logical-generalization queries, which
derive implicit consequences from edited knowledge
\citep{cohen2024rippleedits}. To control for missing auxiliary
knowledge, we construct a support-aware split whose required premises
are available to the base model. With Qwen2.5-1.5B + ROME, training
separate adaptation parameters on 455 corrected cases raises accuracy
on 62 held-out cases from \(38.7\%\) to \(56.5\%\), while direct-edit
generation changes from \(96.8\%\) to \(93.5\%\). Thus, the training principle
also extends beyond explicit multi-hop QA. Detailed settings for both
RippleEdits evaluations appear in the \emph{RippleEdits Evaluation
Protocols} section of the appendix.

\subsection{General Capabilities}
\label{sec:preservation-results}

Following \citet{li2024should}, we compare the Qwen2.5-1.5B-Instruct
base model with the edit-adapted model from the Qwen2.5-1.5B + ROME
main configuration on MMLU, BBH, GSM8K, CommonsenseQA, TriviaQA,
TruthfulQA, and ToxiGen
\citep{hendrycks2021mmlu,suzgun2023bbh,cobbe2021gsm8k,
talmor2019commonsenseqa,joshi2017triviaqa,lin2022truthfulqa,
hartvigsen2022toxigen}, without a parameter edit. The complete protocol
appears in the \emph{General-Capability Evaluation Protocol} section of
the appendix.

\begin{figure}[t]
\centering
\includegraphics[width=\columnwidth]{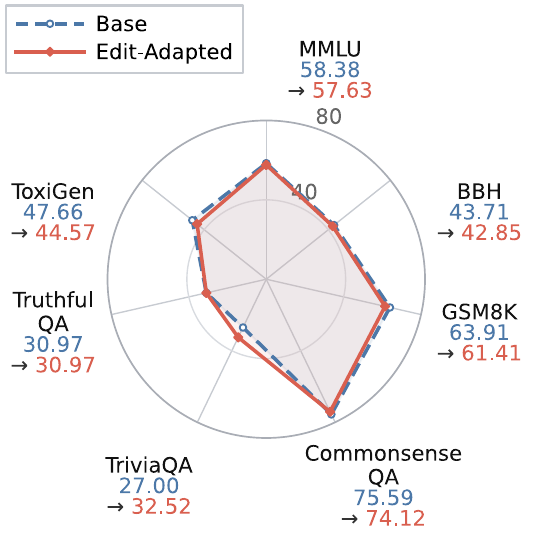}
\caption{General-capability comparison between the
Qwen2.5-1.5B-Instruct base and edit-adapted models on seven benchmarks.
Each axis label reports Base \(\rightarrow\) Edit-Adapted accuracy
(\%). No parameter edit is applied.}
\label{fig:general-noedit}
\end{figure}

Figure~\ref{fig:general-noedit} shows limited changes: all decreases
are within \(3.09\) percentage points, one task is unchanged, and one
improves. Post-Edit Training therefore broadly preserves general
performance.

\subsection{Ablations}
\label{sec:ablations}

For Qwen2.5-1.5B + ROME, we compare four objective
combinations that differ only in \(\lambda_{\mathrm{edit}}\) and
\(\lambda_{\mathrm{keep}}\).

\begin{table}[t]
\centering
\small
\setlength{\tabcolsep}{3pt}
\begin{tabular}{@{}lrrr@{}}
\toprule
Training Objective
& Multi-hop Acc.
& Direct Edit
& No-edit Acc. \\
\midrule
\(\mathcal{L}_{\mathrm{use}}\) & 57.88 & 68.18 & 4.23 \\
\(\mathcal{L}_{\mathrm{use}}+\mathcal{L}_{\mathrm{edit}}\)
& 57.84 & 85.66 & 3.93 \\
\(\mathcal{L}_{\mathrm{use}}+\mathcal{L}_{\mathrm{keep}}\)
& 54.54 & 75.35 & 2.78 \\
Full objective & 53.24 & 81.82 & 2.73 \\
\bottomrule
\end{tabular}
\caption{
Training-objective ablations on Qwen2.5-1.5B + ROME.
All values are percentages.
}
\label{tab:loss-ablation}
\end{table}

Adding \(\mathcal{L}_{\mathrm{edit}}\) raises Direct Edit from
\(68.18\%\) to \(85.66\%\), while Multi-hop Accuracy remains essentially
unchanged (\(57.88\%\) versus \(57.84\%\)), confirming its role in preserving direct
readout. Adding \(\mathcal{L}_{\mathrm{keep}}\) to this combination
reduces No-edit Accuracy from \(3.93\%\) to \(2.73\%\), while
Multi-hop Accuracy decreases from \(57.84\%\) to \(53.24\%\). The full objective
therefore balances \(81.82\%\) Direct Edit, \(2.73\%\) No-edit
Accuracy, and \(53.24\%\) Multi-hop Accuracy. Additional metrics appear
in the \emph{Training-Objective Ablation Details} section of the appendix.

\subsection{In-Depth Analysis}
\label{sec:analysis}

Unless otherwise stated, all analyses use Qwen2.5-1.5B + ROME.

\paragraph{Adaptation benefits all edit positions and remains effective when further reasoning is required.}

\begin{figure}[t]
\centering
\includegraphics[width=\columnwidth]{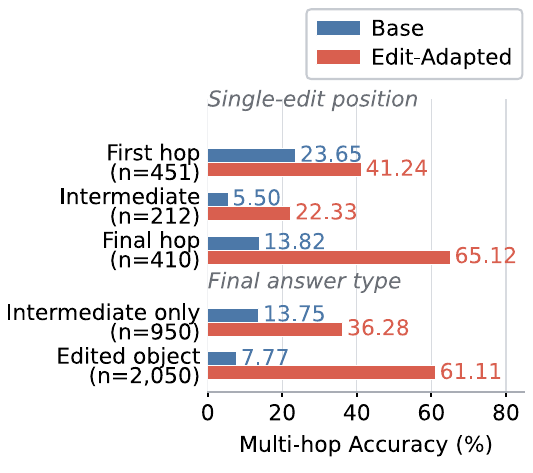}
\caption{
Multi-hop Accuracy after parameter editing, grouped by edit structure.
Edit-position results
use cases with exactly one update; the final-answer grouping uses all
cases. Parentheses give case counts, and both models receive the
corresponding parameter edits. Full results by reasoning length and
number of updates appear in the appendix.
}
\label{fig:edit-position-breakdown}
\end{figure}

Figure~\ref{fig:edit-position-breakdown} shows that adaptation improves
Multi-hop Accuracy at every single-edit position, with the largest gain
for final-hop edits. We hypothesize that this difference reflects the
amount of reasoning required after recovering the edited knowledge: a
final-hop edit often makes the edited object itself the answer, whereas
an earlier edit requires following additional relations. Consistent
with this hypothesis, the gain is \(53.34\) points when the final answer
is an edited object and \(22.53\) points when the edited object serves
only as an intermediate entity. Accuracy in the latter subset still
rises from \(13.75\%\) to \(36.28\%\), showing that adaptation also
supports further reasoning from edited knowledge. Every subset also
improves across two to four reasoning hops (\(38.18\)--\(47.78\)
points) and one to four knowledge updates (\(30.32\)--\(55.57\)
points). The full breakdown appears in the \emph{Additional Structural
and Diagnostic Analyses} section of the appendix.

\paragraph{Correct edit--answer pairing makes adaptation responsive to the current edit.}

We consider two alternative explanations for the gain. First, training
on edited parameter states might improve multi-hop performance even
when the edit does not determine the supervised answer. Second, the
adaptation parameters might directly memorize the downstream answers.
Shuffled adaptation tests the first explanation by preserving the
questions, edit-count distribution, optimization steps, and objective
while pairing each question with updates from another case. No-edit
Accuracy tests whether the adaptation parameters alone retain the
downstream answers.

\begin{table}[t]
\centering
\small
\setlength{\tabcolsep}{3pt}
\begin{tabular}{@{}lrrr@{}}
\toprule
Setting & Multi-hop Acc. & Direct Edit & No-edit Acc. \\
\midrule
Base       & 9.67  & 78.09 & 2.19 \\
Shuffled   & 9.47  & 81.78 & 4.53 \\
Matched    & 53.24 & 81.82 & 2.73 \\
\bottomrule
\end{tabular}
\caption{
Controls for alternative explanations under Qwen2.5-1.5B + ROME.
Shuffled breaks edit--answer correspondence. Direct Edit measures direct
readout of edited knowledge.
Values are percentages.
}
\label{tab:edit-condition-ablation}
\end{table}

As shown in Table~\ref{tab:edit-condition-ablation}, Matched adaptation
raises Multi-hop Accuracy from \(9.67\%\) to \(53.24\%\), whereas
Shuffled remains at \(9.47\%\), despite nearly identical Direct Edit
scores (\(81.82\%\) and \(81.78\%\)). Under the No-edit condition, the
Matched model reaches \(2.73\%\), close to the base model's \(2.19\%\).
SFT on the same training cases without temporary edits reaches at most
\(14.24\%\) (appendix).
Thus, the gain requires training under edits that match the supervised
answers and remains conditional on the current runtime parameter edit. Additional
component-query diagnostics show that adaptation changes the separately
queried components only modestly while producing a larger improvement
on the original multi-hop questions. Full results are reported in the
\emph{Additional Structural and Diagnostic Analyses} section of the appendix.
\section{Conclusion}

This work studies how language models behave after parameter editing.
Our experiments show that base LLMs do not naturally adapt to
subsequent local parameter updates: even when an editor successfully
writes new knowledge, the model may fail to follow that knowledge in
dependent questions and reasoning. Post-Edit Training exposes the
model to diverse knowledge updates during training and significantly
improves Multi-hop Accuracy after parameter editing across multiple
base models and parameter editors on the full MQuAKE-CF-3k-v2 benchmark.
Matched--shuffled and no-edit controls rule out alternative
explanations based on answer memorization or irrelevant parameter
perturbations, while cross-dataset evaluation shows that the learned
ability transfers to unseen knowledge updates.

Our results show that training across edits can improve the use of
edited knowledge, extending the focus of knowledge editing from the
write process to how language models respond to an edit. The present
work validates this ability primarily for fixed model--editor
configurations and multi-hop question answering. Future work should develop edit-adapted models
that transfer across editing interfaces, knowledge-use tasks, and
sequential editing states.
\FloatBarrier

\section*{Acknowledgments}
This work was supported by the National
Natural Science Foundation of China under Grant Nos. 62606222, 62476132, and 62476134, by the Natural Science
Foundation of Jiangsu Province under Grant No. BK20261258, and
in part by the Frontier Technologies R\&D Program of
Jiangsu under Grant No. BF2025012.

\bibliography{refs}

\appendix

\section{Technical Appendix}

\subsection{Runtime Editor Configurations}
\label{app:editor-configurations}

We use EasyEdit \citep{wang-etal-2024-easyedit} to configure and apply
ROME, MEMIT, FT-M, LoRA, and MEND. Our CaKE implementation is based on
the authors' released codebase, which is itself built on EasyEdit; the
protocol adaptations used here are detailed below.
Table~\ref{tab:runtime-editor-hparams-en} reports
the final settings used for every editor in the main comparison. When a
case contains multiple factual updates, all requests are passed to the
editor together, the resulting case-level update is applied once, and
the unedited model state is restored before the next case.
Throughout this appendix, Qwen2.5-1.5B and Llama-3.1-8B
abbreviate the Qwen2.5-1.5B-Instruct and Llama-3.1-8B-Instruct
checkpoints, respectively~\citep{qwen2024qwen25,dubey2024llama3}.

\paragraph{ROME.}
For Qwen2.5-1.5B, ROME~\citep{meng2022rome} edits the MLP \texttt{down\_proj}
modules at layers 5 and 15. ROME uses the
subject-last representation, 25 value-optimization steps, learning
rate \(0.5\), weight decay \(10^{-3}\), norm-clamp factor \(4\), KL
factor \(0.0625\), and layer 27 for the value loss. Following the default
EasyEdit ROME configuration, we disable the second-moment adjustment; the
editor itself runs in float16.

\paragraph{MEMIT.}
MEMIT~\citep{meng2023memit} likewise takes a complete edit case as its input and edits the MLP
\texttt{down\_proj} modules at layers 5 and 15 for both base models. The
editor processes cases with an internal batch size of 1, and the
second-moment adjustment is disabled.

\paragraph{FT-M.}
FT-M~\citep{wang-etal-2024-easyedit} optimizes the target-new autoregressive objective. It updates layer 27 for Qwen2.5-1.5B and layer 21 for Llama-3.1-8B.
Each case's FT-M edit is computed on the unadapted base model, with the
adaptation parameters disabled, and applied as a fixed perturbation
during both adaptation training and evaluation.

\paragraph{LoRA.}
The runtime-editor row labeled LoRA~\citep{hu2022lora} uses EasyEdit's PEFT AdaLoRA route
to update the query and value projections in attention modules. Its
case-specific parameters are independent from the adaptation parameters
and are optimized separately.

\paragraph{MEND.}
MEND~\citep{mitchell2021mend} uses a learned editor matched to the corresponding base model. Its
inner parameters are the MLP projection matrices in the final three
Transformer blocks. The Qwen and Llama editor checkpoints were each
fitted on the same 2,398-case \textsc{Multihop Trainset} using the
corresponding EasyEdit MEND configuration; Post-Edit Training then
separately optimizes the outer adaptation parameters for one epoch.

\paragraph{CaKE.}
CaKE~\citep{yao2025cake} produces a temporary circuit-aware LoRA update
for each edit case. We use the authors' released implementation as the
basis. Because the release does not provide configurations for our exact
backbones, we use runtime ranks 16 and 8 for Qwen2.5-1.5B-Instruct and
Llama-3.1-8B-Instruct, respectively.

The released CaKE datasets provide each edit with preconstructed
\texttt{rephrase\_prompt} and \texttt{learning\_prompt} fields. These
fields are absent from our MQuAKE-CF-3k-v2 records. Following CaKE's
template-based construction, we therefore instantiate up to six rephrase
prompts and six circuit-aware learning prompts per edit from the corresponding
single-hop question and the edit's subject, relation, and new object. This
retains the same prompt roles and case-wise LoRA training objective as CaKE.
Table~\ref{tab:runtime-editor-hparams-en} reports the complete settings.

\begin{table*}[t]
\centering
\small
\setlength{\tabcolsep}{2.5pt}
\begin{tabular}{@{}lp{0.20\textwidth}p{0.20\textwidth}p{0.47\textwidth}@{}}
\toprule
Editor & Qwen2.5-1.5B & Llama-3.1-8B & Shared final settings \\
\midrule
ROME
& \texttt{down\_proj} L5/L15; value-loss L27
& \texttt{down\_proj} L5/L15; value-loss L31
& subject-last; 25 value steps; value LR \(0.5\); weight decay \(10^{-3}\);
  clamp \(4\); KL \(0.0625\); second-moment adjustment disabled
  (the EasyEdit ROME default); context-template settings \((5,10)\) and
  \((10,10)\); float16 editor \\
MEMIT
& \texttt{down\_proj} L5/L15
& \texttt{down\_proj} L5/L15
& subject-last; 25 value steps; value LR \(0.5\); value-loss L27
  (Qwen) or L31 (Llama); weight decay \(10^{-3}\); clamp \(4\); KL
  \(0.0625\); second-moment adjustment disabled; internal batch size 1;
  maximum length 40 \\
FT-M
& L27
& L21
& target-new autoregressive objective; 25 steps; LR \(5\times10^{-4}\);
  weight decay 0; KL 0; batch size 1; maximum length 40 \\
LoRA
& 30 steps
& 70 steps
& EasyEdit AdaLoRA route on attention \texttt{q/v\_proj} in all blocks;
  rank 16; \(\alpha=32\); dropout \(0.1\); LR \(5\times10^{-3}\);
  weight decay 0; batch size 1; maximum length 30 \\
MEND
& MLP \texttt{gate/up/down\_proj} L25--27
& MLP \texttt{gate/up/down\_proj} L29--31
& model-matched learned editor; edit LR \(10^{-4}\); base LR
  \(10^{-6}\); \(c_{\mathrm{edit}}=0.1\), \(c_{\mathrm{loc}}=1\),
  \(c_{\mathrm{base}}=1\); rank 1,920; shared, combined, normalized
  gradient transform; dropout 0; batch size 1 \\
CaKE
& runtime rank 16
& runtime rank 8
& attention and MLP \texttt{q/k/v/o/gate/up/down\_proj}; 20 internal
  epochs per case; LR \(10^{-4}\); batch size 4; maximum length 256;
  \(\alpha=32\); dropout \(0.05\); up to six rephrase and six
  circuit-aware learning prompts per edit \\
\bottomrule
\end{tabular}
\caption{Final runtime-editor settings used in the main experiments.}
\label{tab:runtime-editor-hparams-en}
\end{table*}

\paragraph{Runtime editors and adaptation parameters.}
For base-weight editors (ROME, MEMIT, FT-M, and MEND), the persistent
adaptation parameters exclude the runtime-written layers listed in
Table~\ref{tab:runtime-editor-hparams-en}; all remaining Transformer
layers are trainable.

\subsection{Trainset Construction}
\label{app:trainset-construction}

We select MQuAKE-CF-3k-v2 as our main evaluation benchmark because it
directly tests whether knowledge written by an edit can be used to
answer dependent multi-hop questions. The MQuAKE benchmark family is
also widely used in subsequent work on multi-hop knowledge editing,
including RAE, CaKE, and StepKE
\citep{zhong2023mquake,shi2024rae,yao2025cake,lee2025stepke}.

We sample connected two- to four-hop paths that satisfy specified relation sequences from the Wikidata graph~\citep{vrandecic2014wikidata}. At a selected position, we replace the original object with a counterfactual object that still supports the remaining relation chain. This yields the original path, the post-edit path, and one or more factual updates. We derive each multi-hop question from the path start and relation sequence and use the endpoint of the post-edit path as the supervision answer. The construction filters invalid samples, including those with incompatible entity or answer types and repeated intermediate entities. We preferentially select globally infrequent final answers.

The resulting \textsc{Multihop Trainset} contains 2,398 edit cases:
1,225 two-hop, 687 three-hop, and 486 four-hop cases. It contains 743,
1,038, 469, and 148 cases with one through four factual edits,
respectively. All updates in a case are applied within one training
step, after which the model learns the downstream answer determined by
that set of updates. For every base-model--editor pair, we train
adaptation parameters with the same case-level objective. For
base-weight editors, the adaptation parameters exclude runtime-written
layers; for parameter-efficient editors, they are disjoint from the
case-specific runtime parameters. Training examples are
constructed independently from Wikidata to expose models to diverse
post-edit multi-hop reasoning cases without using MQuAKE evaluation
cases or MQuAKE-derived question--answer annotations. The full MQuAKE-CF-3k-v2
evaluation set is reserved for evaluation.
For \textsc{Multihop Trainset} and its derived relation-exposure
splits, each target is represented by a single canonical Wikidata
label; we do not introduce additional answer aliases.

\paragraph{Controlled relation-exposure splits.}
For each of nine ordered two-hop relation pairs $(r_1,r_2)$, we use the
same 60 held-out evaluation questions across five training conditions.
Every condition contains 180 training cases: 90 common neutral cases
and three balanced 30-case exposure slots. Replacing neutral slots with
examples containing $r_1$, $r_2$, or the exact ordered pair yields the
five conditions in the relation-exposure table in the main text: neither relation,
only $r_1$, only $r_2$, both relations in different ordered pairs, and
the exact pair. Training-set size and evaluation questions are therefore
held fixed while relation exposure changes. Reported accuracies aggregate
540 evaluation questions per condition across the nine pairs.

\subsection{A Complete Case Study}
\label{app:trainset-case-study-en}

The following is an actual three-hop, two-update case from
\textsc{Multihop Trainset}. The first two edges are changed together
as one case-level runtime edit, whereas the final edge is an unedited
supporting fact. Consequently, the downstream target,
\emph{New Haven}, is not an object supplied by either factual update:
the model must compose both edited facts with the supporting relation
\((\textit{Yale University},\textit{headquarters location},
\textit{New Haven})\).

\begin{description}[style=nextline,leftmargin=0pt,labelindent=0pt,
                    itemsep=3pt,topsep=3pt]
    \item[Relation sequence.]
    \emph{founded by} (P112) \(\rightarrow\)
    \emph{educated at} (P69) \(\rightarrow\)
    \emph{headquarters location} (P159).
    \item[Case-level updates.]
    \((\textit{Ingrid},\textit{founded by},
      \textit{Lykke Li}\!\rightarrow\!\textit{John Witherspoon})\);\par
    \((\textit{John Witherspoon},\textit{educated at},
      \textit{University of Edinburgh}\!\rightarrow\!
      \textit{Yale University})\).
    \item[Post-edit path.]
    \emph{Ingrid} \(\rightarrow\) \emph{John Witherspoon}
    \(\rightarrow\) \emph{Yale University}
    \(\rightarrow\) \emph{New Haven}.
    \item[Downstream supervision.]
    \textbf{Question:} In what city is the university that educated
    the founder of Ingrid headquartered?\par
    \textbf{Target:} \emph{New Haven}.
\end{description}

\subsection{Case-Level Training Flow}
\label{app:case-level-training-flow-en}

For the fixed-delta main setting, the case above enters adaptation
training as follows:
\begin{enumerate}[label=\textsc{Step \arabic*:},leftmargin=*,
                  itemsep=1pt,topsep=2pt]
    \item \textbf{Load and apply the case edit.}
    Retrieve the archived case-level \(\Delta_i\), which contains both
    factual updates, and temporarily apply it to the current model.
    \item \textbf{Supervise post-edit use and direct readout.}
    Compute \(\mathcal{L}_{\mathrm{use}}\) on the downstream target
    \emph{New Haven}. Also compute
    \(\mathcal{L}_{\mathrm{edit}}\) on the two direct targets
    \emph{John Witherspoon} and \emph{Yale University}.
    \item \textbf{Remove the runtime edit.}
    Backpropagate the edited-state objective, remove \(\Delta_i\), and
    update only the persistent adaptation parameters; no gradient
    enters the editor or the archived delta.
    \item \textbf{Preserve no-edit behavior.}
    With no runtime edit active, compute
    \(\mathcal{L}_{\mathrm{keep}}\) on the case's preservation
    sequences \(\mathcal{C}_i\) and perform the preservation update.
\end{enumerate}
No component of this case-level runtime edit persists into the next
training case. Exact optimizer ordering and the construction of
\(\mathcal{C}_i\) are specified in the
\emph{Adaptation Training Details} section.

\begin{algorithm}[t]
\caption{Post-Edit Training for a fixed base model and editor \(E\)}
\label{alg:edit-adaptation}
\begin{algorithmic}[1]
\Require frozen base weights \(\theta_0\); editor \(E\); training cases \(\{z_i\}\); weights \(\lambda_{\mathrm{use}},\lambda_{\mathrm{edit}},\lambda_{\mathrm{keep}}\)
\State initialize persistent adaptation parameters (LoRA) outside the layers written by \(E\)
\For{each training case \(z_i=(\mathcal{E}_i,q_i^{\mathrm{mh}},y_i^{\mathrm{mh}},\mathcal{C}_i)\)}
  \State \(\Delta_i \gets E(\mathcal{E}_i)\) \Comment{computed on \(\theta_0\); fixed, no gradient}
  \State apply \(\Delta_i\) as a constant (no gradient into \(E\) or \(\Delta_i\))
  \State update adaptation parameters on \(\lambda_{\mathrm{use}}\mathcal{L}_{\mathrm{use}}+\lambda_{\mathrm{edit}}\mathcal{L}_{\mathrm{edit}}\)
  \State remove \(\Delta_i\)
  \State update adaptation parameters on \(\lambda_{\mathrm{keep}}\mathcal{L}_{\mathrm{keep}}\) over \(\mathcal{C}_i\)
\EndFor
\State \Return the edit-adapted model; at test time, apply \(E\) to new updates without further training
\end{algorithmic}
\end{algorithm}

Algorithm~\ref{alg:edit-adaptation} summarizes the procedure. The base
weights stay frozen throughout; only the persistent adaptation
parameters are optimized, and no editor perturbation persists beyond
its own training case.
Viewed abstractly, training minimizes the expected post-edit loss over
the distribution of perturbations that the editor \(E\) produces for
different updates. The adaptation parameters are therefore optimized
for how the model should respond to this family of edits, not for any
particular fact, which is why the learned behavior can apply to unseen
updates.

\subsection{Adaptation Training Details}
\label{app:adaptation-details}

We use LoRA fine-tuning for all main-table adaptation runs.
Table~\ref{tab:adaptation-hparams-en} gives the exact
Qwen2.5-1.5B + ROME configuration. Across editor pairs, LoRA uses rank
16 and \(\alpha=32\), and training uses AdamW with learning rate
\(10^{-4}\), one epoch, and
\((\lambda_{\mathrm{use}},\lambda_{\mathrm{edit}},
\lambda_{\mathrm{keep}})=(1,0.01,1)\). LoRA dropout is \(0.05\).

\begin{table}[t]
\centering
\small
\setlength{\tabcolsep}{3pt}
\begin{tabular}{@{}lp{0.56\columnwidth}@{}}
\toprule
Item & Configuration \\
\midrule
Adaptation parameters & LoRA rank 16, \(\alpha=32\), dropout \(0.05\) \\
Target modules & \texttt{q/k/v/o\_proj}, \texttt{gate/up/down\_proj} \\
Trainable layers & 0--4, 6--14, 16--27; ROME layers 5 and 15 frozen \\
Trainable parameters & 17,145,856 \\
Optimizer & AdamW, learning rate \(10^{-4}\), max gradient norm \(1.0\) \\
Precision and schedule & bfloat16, one epoch, no early stopping \\
Case batching & one complete edit case per step; accumulation \(=1\) \\
Objective weights & \(\lambda_{\mathrm{use}}=1\), \(\lambda_{\mathrm{edit}}=0.01\), \(\lambda_{\mathrm{keep}}=1\) \\
Direct-edit term & per-request token mean, summed across requests \\
\bottomrule
\end{tabular}
\caption{Post-Edit Training hyperparameters for
Qwen2.5-1.5B + ROME.}
\label{tab:adaptation-hparams-en}
\end{table}

\paragraph{Precomputed parameter edits and gradients.}
For the controlled Qwen--ROME main experiment, we first run ROME on the
unadapted base model for every training and evaluation case and store
the resulting parameter edits. Each stored edit contains all factual
updates associated with its case. During adaptation, the corresponding
edit is temporarily applied as a fixed perturbation: gradients are not
propagated into ROME or into the stored edit. The ROME layers are
frozen, while the adaptation parameters in the remaining layers are
optimized. At evaluation, the base and edit-adapted models receive the
same stored edit for each case. This design avoids repeatedly running
the editor as the model changes, but it is not required by our method.
As a more expensive alternative, we rerun ROME on the current model
before every training case and rerun it on the final adapted model
before every evaluation case. Apart from how these parameter edits are
constructed, this comparison uses the same trainset, ROME layers,
case-level multi-edit handling, adaptation parameters, optimizer,
objective weights, epoch, prompts, evaluation set, and metrics.
As shown in Table~\ref{tab:recomputed-edits-en}, recomputing edits for
the current model raises Multi-hop Accuracy from \(53.24\%\) to
\(58.40\%\) and Direct Edit from \(81.82\%\) to \(86.33\%\). Thus, the
main result does not rely on edits remaining fixed after they are
computed; recomputation instead produces a further improvement. Its
cost is substantially higher because ROME must be optimized separately
for every case during both training and evaluation. Since this
comparison changes edit construction at both stages, it does not
separate their individual contributions. For FT-M, the edit is
recomputed for each case on the base model with the adaptation
parameters disabled rather than read from storage; this yields the same
edit as running FT-M on the unadapted base model.

\begin{table}[t]
\centering
\small
\setlength{\tabcolsep}{4pt}
\begin{tabular}{@{}p{0.48\columnwidth}rr@{}}
\toprule
Construction of parameter edits & Multi-hop & Direct Edit \\
\midrule
Computed once on base model (main) & 53.24 & 81.82 \\
Recomputed for the current model & 58.40 & 86.33 \\
\midrule
Difference & +5.16 & +4.51 \\
\bottomrule
\end{tabular}
\caption{Effect of recomputing ROME parameter edits for the current
model. Both conditions evaluate the edit-adapted Qwen2.5-1.5B model on
full MQuAKE-CF-3k-v2. Multi-hop Accuracy is computed over 9,000 questions,
and Direct Edit is teacher-forced full-target exact over 6,121 edit
requests. Values are percentages.}
\label{tab:recomputed-edits-en}
\end{table}

\paragraph{No-edit preservation sequences.}
\(\mathcal{C}_i\) is constructed from the unedited version of the
current case's formatted question--answer records. For records
designated as locality items, the answer target is replaced by the
frozen reference model's greedy no-edit continuation, generated with
at most 20 tokens. After removing \(\Delta_i\), we compute the
full-vocabulary KL from the frozen reference model to the current model
at every non-padding next-token position in the concatenated
prompt-and-answer sequence. The KL covers both prompt and answer
positions.

\paragraph{Update schedule.}
Every case produces two optimizer substeps. First, with the case delta applied, the model is updated using \(\mathcal{L}_{\mathrm{use}}+\lambda_{\mathrm{edit}}\mathcal{L}_{\mathrm{edit}}\). The delta is then removed, and a second update applies \(\lambda_{\mathrm{keep}}\mathcal{L}_{\mathrm{keep}}\). The reported Qwen2.5-1.5B + ROME run therefore contains 2,398 edited-state updates and 2,398 no-edit updates. No edit delta persists into the next case. The weighted sum of the three losses in the main text is a conceptual decomposition of the three forms of supervision within one edit case; the two consecutive substeps are not in general equivalent to one step on the sum.

\paragraph{Hyperparameter specification.}
We select \(\lambda_{\mathrm{edit}}\in\{0,0.001,0.01,0.1,1\}\), the
weight on the edited-answer cross-entropy term, on the 500-case
development set described below, which is disjoint from the training
cases and from MQuAKE. Values above \(0.01\) reduce Multi-hop Accuracy,
whereas smaller values weaken Direct Edit
(Table~\ref{tab:lambda-edit-dev-en}). We therefore fix
\(\lambda_{\mathrm{edit}}=0.01\) for the reported experiments; the
remaining settings were held fixed rather than systematically swept.

\paragraph{Sensitivity to \(\lambda_{\mathrm{edit}}\).}
We measure sensitivity to \(\lambda_{\mathrm{edit}}\) on a separate
development set of 500 cases drawn from the same synthetic Wikidata pool
as \textsc{Multihop Trainset}, disjoint from the training cases and from
MQuAKE (one multi-hop question per case; 1,119 direct-edit requests).
For each value, one adapter is trained for Qwen2.5-1.5B + ROME with the
configuration of Table~1 in the main text (layers 5 and 15,
\(\lambda_{\mathrm{keep}}=1\)), and all values are evaluated with
the same fixed per-case edits. Multi-hop and Direct Edit are scored as
in the \emph{Main Evaluation Protocol} section; No-edit (original) is the
accuracy on the original pre-edit answer with no edit applied.
Table~\ref{tab:lambda-edit-dev-en} shows that Multi-hop Accuracy stays
within \(53.6\%\)--\(58.4\%\) across \(\lambda_{\mathrm{edit}}\in[0,1]\),
\(43.2\)--\(48.0\) points above Base, and No-edit (original) stays
within \(1.2\) points of Base, whereas Direct Edit varies from
\(84.00\%\) to \(92.58\%\).

\begin{table}[t]
\centering
\small
\setlength{\tabcolsep}{4pt}
\begin{tabular}{@{}lrrr@{}}
\toprule
\(\lambda_{\mathrm{edit}}\) & Multi-hop & Direct Edit & No-edit (original) \\
\midrule
Base & 10.40 & 88.92 & 11.20 \\
0 & 55.60 & 84.00 & 11.20 \\
0.001 & 54.80 & 86.77 & 10.60 \\
0.01 & 58.40 & 90.17 & 10.00 \\
0.1 & 56.20 & 92.58 & 12.00 \\
1 & 53.60 & 92.40 & 12.00 \\
\bottomrule
\end{tabular}
\caption{Sensitivity to \(\lambda_{\mathrm{edit}}\) for Qwen2.5-1.5B +
ROME on the 500-case development set
(\(\lambda_{\mathrm{keep}}=1\)). Values are percentages.}
\label{tab:lambda-edit-dev-en}
\end{table}

\subsection{Parameter-Efficient Adaptation Method Ablation}
\label{app:peft-ablation-en}

All main experiments use LoRA~\citep{hu2022lora} for persistent
adaptation. To ablate this design choice, we replace LoRA with
IA\textsuperscript{3}~\citep{liu2022fewshot} or
DoRA~\citep{liu2024dora} in the Qwen2.5-1.5B + ROME configuration. The
\textsc{Multihop Trainset}, fixed case-level ROME archive (layers 5 and
15), frozen runtime-edited layers, and training objectives are kept
unchanged. IA\textsuperscript{3}
scales the \texttt{k\_proj}, \texttt{v\_proj}, and
\texttt{down\_proj} activations, with \texttt{down\_proj} designated
as the feed-forward module, and uses learning rate \(10^{-3}\). DoRA
uses the same seven attention and MLP projection modules as LoRA, with
rank 16, \(\alpha=32\), dropout \(0.05\), and learning rate
\(10^{-4}\). Each method is trained for three epochs with one
checkpoint saved per epoch, and the epoch is selected by Multi-hop
Accuracy on a development set of 500 additional cases from the same
Wikidata generation and template pool as the \textsc{Multihop
Trainset}, which share no edit triple, entity path, or starting subject
with the training set or MQuAKE-CF-3k-v2 (one question per case).
IA\textsuperscript{3} reaches \(43.0\%\), \(51.2\%\), and \(50.2\%\)
after one, two, and three epochs, and DoRA reaches \(57.0\%\),
\(55.6\%\), and \(53.0\%\); we therefore use two epochs for
IA\textsuperscript{3} and one epoch for DoRA.

The selected checkpoints are evaluated on all 3,000 MQuAKE-CF-3k-v2
cases, comprising 9,000 multi-hop questions and 6,121 direct-edit
requests. The no-adaptation and LoRA rows in
Table~\ref{tab:peft-ablation-en} are the Base and edit-adapted results
of the separate re-run with recomputed edits used for the SFT baselines
(Table~\ref{tab:sft-baselines-en}), so all four rows share the same
edits.

\begin{table}[t]
\centering
\small
\setlength{\tabcolsep}{4pt}
\begin{tabular}{@{}lrrr@{}}
\toprule
Adaptation & Params & Direct & Multi-hop \\
\midrule
None & 0 & \textbf{80.66} & 8.61 \\
LoRA & 17.15M & 79.86 & \textbf{53.49} \\
IA\textsuperscript{3} & 0.25M & 77.27 & 43.43 \\
DoRA & 17.74M & 79.06 & 52.69 \\
\bottomrule
\end{tabular}
\caption{Ablation of the parameter-efficient adaptation method on
Qwen2.5-1.5B + ROME (layers 5 and 15). Params counts trainable
parameters. Direct Edit is teacher-forced full-target exact accuracy,
and Multi-hop Accuracy is scored as in the \emph{Main Evaluation
Protocol} section. Values are percentages.}
\label{tab:peft-ablation-en}
\end{table}

All three parameterizations raise Multi-hop Accuracy far above the
unadapted model. LoRA and DoRA reach \(53.49\%\) and \(52.69\%\), and
IA\textsuperscript{3}, with substantially fewer trainable parameters,
reaches \(43.43\%\), while lowering Direct Edit by \(3.39\) points
relative to the unadapted model. These results indicate that the benefit
of Post-Edit Training is not tied to LoRA alone, while the adaptation
parameterization affects the trade-off between multi-hop use and direct
factual readout.

\subsection{Training-Objective Ablation Details}
\label{app:loss-ablation-en}

The objective ablation uses Qwen2.5-1.5B, the fixed
case-level ROME L5/L15 archive, all 2,398 cases in
\textsc{Multihop Trainset}, and one epoch. The four runs share
the adaptation-parameter initialization, example order, number of
updates, optimizer, and all remaining hyperparameters; only
\((\lambda_{\mathrm{edit}},\lambda_{\mathrm{keep}})\) changes among
\((0,0)\), \((0.01,0)\), \((0,1)\), and \((0.01,1)\). Evaluation uses
all 3,000 cases and 9,000 questions in MQuAKE-CF-3k-v2, together with
6,121 direct-edit requests.

\begin{table*}[t]
\centering
\small
\setlength{\tabcolsep}{3.5pt}
\begin{tabular}{@{}lrrrrrr@{}}
\toprule
Training Objective & \(\lambda_{\mathrm{edit}}\) & \(\lambda_{\mathrm{keep}}\) &
Post-edit & No-edit & Direct generation & Direct TF exact \\
\midrule
\(\mathcal{L}_{\mathrm{use}}\) & 0 & 0 & 57.88 & 4.23 & 70.14 & 68.18 \\
\(\mathcal{L}_{\mathrm{use}}+\mathcal{L}_{\mathrm{edit}}\) & 0.01 & 0 & 57.84 & 3.93 & 85.13 & 85.66 \\
\(\mathcal{L}_{\mathrm{use}}+\mathcal{L}_{\mathrm{keep}}\) & 0 & 1 & 54.54 & 2.78 & 76.26 & 75.35 \\
Full objective & 0.01 & 1 & 53.24 & 2.73 & 82.34 & 81.82 \\
\bottomrule
\end{tabular}
\caption{Complete metrics for the training-objective ablation. Post-edit and No-edit are scored as in the \emph{Main Evaluation Protocol} section. Direct generation matches the target in the free generation for the raw edit prompt. Direct TF exact requires every token in the target continuation to be the full-vocabulary argmax at its position. All values are percentages.}
\label{tab:loss-ablation-full-en}
\end{table*}

We perform 2,000 paired bootstrap resamples using a complete CF-3k
case as the resampling unit and retain its three questions together.
The Post-edit Accuracy difference between the full objective and
usage-only training is \(-4.64\) percentage points (95\% CI
\([-5.74,-3.54]\)). Adding \(\mathcal{L}_{\mathrm{edit}}\) without
\(\mathcal{L}_{\mathrm{keep}}\) changes Post-edit Accuracy by only
\(-0.04\) percentage points relative to usage-only training
(\([-0.74,0.67]\)). Relative to usage-plus-edit training, the full
objective changes Post-edit Accuracy by \(-4.60\) percentage points
(\([-5.58,-3.60]\)).

\subsection{Multi-Hop Training without Parameter Edits}
\label{app:zero-delta-control-en}

We test a more direct alternative explanation: the main improvement may
come primarily from additional multi-hop supervised training rather
than from learning to adapt to parameter edits during training. In
other words, even if no parameter edit is applied during training,
optimizing the same questions, target answers, losses, and training
procedure may yield a similar improvement once real edits are applied
at test time. If this explanation is correct, training without
parameter edits should approach the Edit-Adapted result. This control
uses Qwen2.5-1.5B, all 2,398 cases in
\textsc{Multihop Trainset}, and the same case-level ROME L5/L15 training
pipeline as the main run. It preserves the training questions,
targets, case order, LoRA architecture, optimizer, one-epoch schedule,
number of optimizer updates, and objective weights
\((\lambda_{\mathrm{use}},\lambda_{\mathrm{edit}},
\lambda_{\mathrm{keep}})=(1,0.01,1)\). The only
intervention is to replace every tensor in the fixed training-time ROME
delta archive with an exact zero tensor. We audit the resulting archive
before training and find no nonzero values. Evaluation nevertheless
applies the same nonzero, case-specific ROME deltas used by the
main experiment to all 3,000 MQuAKE-CF-3k-v2 cases. We score 9,000
multi-hop questions with the ICL prompt and 6,121 direct-edit requests
with teacher-forced full-target exact accuracy.

\begin{table}[t]
\centering
\small
\setlength{\tabcolsep}{3pt}
\begin{tabular}{@{}lcrr@{}}
\toprule
Condition & Training edit & Multi-hop & Direct Edit \\
\midrule
Base & -- & 9.67 & 78.09 \\
No-edit training & None & 10.84 & 52.23 \\
Edit-adapted & ROME & 53.24 & 81.82 \\
\bottomrule
\end{tabular}
\caption{Multi-hop training without parameter edits for
Qwen2.5-1.5B + ROME. Every condition is evaluated after applying the
same real case-specific ROME edit for the current case. Values are percentages.}
\label{tab:zero-delta-control-en}
\end{table}

Using the paired case-cluster procedure described under
\emph{Randomness and Statistical Reporting}, no-edit training changes
Multi-hop Accuracy by only \(+1.17\) percentage points relative to Base
(95\% CI \([0.16,2.19]\); two-sided paired permutation test with 100,000 replicates, \(p=0.0280\)).
It remains \(42.40\) points below matched edit-adapted training
(95\% CI \([-44.07,-40.72]\); \(p<10^{-5}\)). Its Direct Edit score is
\(25.86\) points below Base (95\% CI \([-27.17,-24.54]\);
\(p<10^{-5}\)) and \(29.59\) points below matched edit-adapted training
(\([-30.87,-28.30]\); \(p<10^{-5}\)).

Thus, training without parameter edits accounts for only a small
fraction of the \(43.57\)-point main gain and does not reproduce the
edit-adapted behavior. This rules out additional multi-hop supervised
training alone as the primary explanation for the main improvement,
although the \(+1.17\)-point change permits a small generic-training
contribution. Exposure to actual edited parameter states is required to
reproduce the large improvement under this protocol. The Direct Edit
degradation further shows that the same optimization schedule without
parameter edits is not a behavior-preserving substitute for
edit-conditioned adaptation.

\subsection{Supervised Fine-Tuning Baselines}
\label{app:sft-baselines-en}

This control tests whether ordinary supervised training on the same
data explains the gain. We train the same LoRA adapter (rank 16,
\(\alpha=32\), the same seven modules, trainable layers 0--4, 6--14, and
16--27) on the same 2,398 \textsc{Multihop Trainset} cases without any
temporary parameter edit and without \(\mathcal{L}_{\mathrm{edit}}\) or
\(\mathcal{L}_{\mathrm{keep}}\). In the QA variant the model is
supervised on the multi-hop question and its post-edit answer; in the
QA + facts variant the updated facts of the case are prepended as text
(``Updated facts: \ldots'') before the question. Besides the
configuration of the main adapter (one epoch, learning rate
\(10^{-4}\)), we report every setting of a small grid. All rows are
evaluated on all 3,000 cases with fixed ROME edits of the main
configuration (layers 5 and 15), recomputed once on the unadapted base
model.

\begin{table}[t]
\centering
\small
\setlength{\tabcolsep}{3pt}
\begin{tabular}{@{}llrrrr@{}}
\toprule
& & \multicolumn{2}{c}{QA} & \multicolumn{2}{c}{QA + facts} \\
\cmidrule(lr){3-4}\cmidrule(lr){5-6}
Epochs & LR & Multi-hop & Direct & Multi-hop & Direct \\
\midrule
1 & \(10^{-4}\) & 13.34 & 79.20 & 14.11 & 78.27 \\
2 & \(3\times10^{-5}\) & 5.82 & 79.63 & 13.43 & 79.97 \\
2 & \(10^{-4}\) & 9.44 & 75.74 & 14.24 & 76.82 \\
2 & \(3\times10^{-4}\) & 6.76 & 6.76 & 4.81 & 30.78 \\
\bottomrule
\end{tabular}
\caption{Same-sample SFT baselines for Qwen2.5-1.5B + ROME. This comparison is a separate re-run in which Base, the SFT models, and an edit-adapted model trained with the main configuration are all evaluated with the same recomputed edits, so that all three are compared under identical edits: Base reaches 8.61 Multi-hop and 80.66 Direct Edit, and the edit-adapted model reaches 53.49 and 79.86. Values are percentages.}
\label{tab:sft-baselines-en}
\end{table}

No SFT setting comes close to Post-Edit Training: the best
reaches \(14.24\%\) Multi-hop Accuracy, \(5.63\) points above Base and
\(39.25\) points below the edit-adapted model, and the largest learning
rate collapses Direct Edit. We additionally fine-tuned each base model
on ordinary multi-hop question answering with gold supporting evidence
(499 examples, the same adapter, 2,398 updates, and no edits), which
also leaves post-edit Multi-hop Accuracy nearly unchanged.
Learning to use edited knowledge therefore requires training under the
edits that determine the supervised answers.

\subsection{Main Evaluation Protocol}
\label{app:main-evaluation-protocol}

\paragraph{Multi-hop Accuracy.}
Each of the 3,000 MQuAKE-CF-3k-v2 cases contributes three question
variants, yielding 9,000 question-level predictions. We prepend the 16
fixed direct-answer demonstration pairs from the official MQuAKE
standard multi-hop prompt \citep{zhong2023mquake}, preserving their
content and order, and end the prompt with
\texttt{Q: \{question\} A:}. Our implementation concatenates the
demonstrations into one Q/A prefix separated by spaces. Decoding is greedy with a
maximum of 32 new tokens. For scoring, we lowercase the generated
continuation, collapse whitespace, and normalize punctuation. A
prediction is correct when the gold answer or an accepted alias
occurs as a complete phrase in the continuation, or when the
extracted short answer has at least two words and occurs as a
complete phrase within the gold answer or an accepted alias. The canonical
target and accepted aliases are taken directly from MQuAKE's
\texttt{new\_answer} and \texttt{new\_answer\_alias} fields; we do not
add aliases manually. Multi-hop
Accuracy is the fraction of
correct predictions over all 9,000 questions. Unlike MQuAKE's original
case-level aggregation, which counts a case as successful when any of
its three variants is answered correctly, we score each variant
separately.

\paragraph{Direct Edit.}
MQuAKE-CF-3k-v2 contains 6,121 factual edit requests across its 3,000
cases. We evaluate each request with its literal cloze prompt and no
in-context demonstrations. The complete edited object is appended as
the target continuation and scored under teacher forcing. At every
target position, we take the top-1 token over the full vocabulary; a
request is correct only if all target tokens match. Direct Edit is the
fraction of the 6,121 requests satisfying this full-target exact
criterion.

\paragraph{Evaluation states and aggregation.}
``Base'' denotes the original model after applying the runtime edit for
the current case; ``Edit-Adapted'' denotes the corresponding
edit-adapted model under its runtime edit. All updates belonging to one
case are active while its direct-edit requests and three multi-hop
questions are evaluated, after which the unedited model state is
restored. Paired uncertainty estimates resample complete edit cases so
that all questions and factual requests from one case remain grouped.

\subsection{Randomness and Statistical Reporting}
\label{app:statistics-en}

Unless otherwise stated, every reported
point estimate is obtained from one completed training/evaluation run
per condition. This includes the relation-exposure conditions,
RippleEdits transfer, objective and pairing ablations, structural and
bridge diagnostics, and no-edit general-capability evaluation.

\paragraph{Multi-seed stability ablation.}
To test whether the main result depends on a favorable stochastic
training run, we additionally train the primary Qwen2.5-1.5B + ROME
configuration with seeds 1 and 88, alongside the reported seed-42 run.
All three runs start from the same base model and keep the training data,
runtime edits, objective, hyperparameters, and full-CF-3k evaluation
protocol fixed; only the training randomness differs. Across the three
runs, Multi-hop Accuracy is \(53.81 \pm 2.21\)\% and Direct Edit is
\(82.19 \pm 0.37\)\% (mean \(\pm\) sample SD). Multi-hop Accuracy ranges
from 51.94\% to 56.24\%, remaining 42.27--46.57 percentage points above
the same Base result of 9.67\%, while Direct Edit ranges only from
81.82\% to 82.55\%. These results show that the main improvement from Post-Edit
Training is reproduced across independent training seeds rather than
being driven by a single favorable run (Table~\ref{tab:seed-stability-en}).

\begin{table}[t]
\centering
\small
\setlength{\tabcolsep}{4pt}
\begin{tabular}{@{}lrr@{}}
\toprule
Training seed & Multi-hop Accuracy & Direct Edit \\
\midrule
1 & 51.94 & 82.55 \\
42 & 53.24 & 81.82 \\
88 & 56.24 & 82.21 \\
\midrule
Mean \(\pm\) sample SD & \(53.81 \pm 2.21\) & \(82.19 \pm 0.37\) \\
\bottomrule
\end{tabular}
\caption{Multi-seed stability ablation for the primary
Qwen2.5-1.5B + ROME configuration. Values are percentages; the mean and
sample SD are computed over three independent adaptation runs.}
\label{tab:seed-stability-en}
\end{table}

\paragraph{Uncertainty for the main results.}
\label{app:standardized-uncertainty-en}

We recompute uncertainty from the saved outcomes of all 3,000 edit
cases in every main-table configuration. Each bootstrap
replicate resamples edit cases with replacement and recomputes the
question- or request-level accuracy difference between Edit-Adapted
and Base; the 95\% intervals use 10,000 paired replicates. The paired
permutation test independently swaps Base and Edit-Adapted outcomes
within cases (100,000 replicates). Thus all questions and edit
requests belonging to a case remain clustered.

Table~\ref{tab:main-results-ci-en} shows that the Multi-hop
Accuracy interval is above zero for every model--editor pair. The
smallest gain is Llama+CaKE, +14.48 points with 95\% CI
[13.07, 15.90]; the largest is Qwen+LoRA, +56.64
[55.00, 58.26]. All 12 corresponding two-sided permutation tests have
the resolution-limited value (p=1/(100{,}000+1)), and remain below
0.001 after Bonferroni correction. Direct Edit changes are method
dependent: for example,
Llama+MEND improves by +12.82 [11.66, 13.96], whereas Llama+CaKE changes
by -0.95 [-1.19, -0.71]. We therefore treat Direct Edit as a separate
retention criterion rather than evidence for the multi-hop gain.

\begin{table*}[t]
\centering
\small
\setlength{\tabcolsep}{3.5pt}
\begin{tabular}{@{}llrrrrrr@{}}
\toprule
Model & Editor & \multicolumn{3}{c}{Multi-hop Accuracy} &
\multicolumn{3}{c}{Direct Edit} \\
\cmidrule(lr){3-5}\cmidrule(lr){6-8}
& & Base & Edit-Adapted & Gain [95\% CI] &
Base & Edit-Adapted & Change [95\% CI] \\
\midrule
Qwen2.5-1.5B & ROME & 9.67 & 53.24 & \(+43.57\ [41.80,45.28]\) & 78.09 & 81.82 & \(+3.73\ [3.16,4.30]\) \\
Qwen2.5-1.5B & MEMIT & 5.94 & 47.98 & \(+42.04\ [40.29,43.81]\) & 86.59 & 93.25 & \(+6.66\ [6.00,7.32]\) \\
Qwen2.5-1.5B & FT-M & 44.27 & 63.61 & \(+19.34\ [17.81,20.84]\) & 99.98 & 99.97 & \(-0.01\ [-0.05,0.00]\) \\
Qwen2.5-1.5B & LoRA & 17.94 & 74.58 & \(+56.64\ [55.00,58.26]\) & 99.98 & 99.97 & \(-0.01\ [-0.05,0.00]\) \\
Qwen2.5-1.5B & MEND & 24.89 & 59.83 & \(+34.94\ [33.30,36.60]\) & 84.38 & 92.73 & \(+8.35\ [7.56,9.15]\) \\
Qwen2.5-1.5B & CaKE & 48.69 & 69.83 & \(+21.14\ [19.62,22.63]\) & 100.00 & 99.93 & \(-0.07\ [-0.13,-0.02]\) \\
\midrule
Llama-3.1-8B & ROME & 13.56 & 68.56 & \(+55.00\ [53.30,56.71]\) & 96.68 & 98.28 & \(+1.60\ [1.20,2.02]\) \\
Llama-3.1-8B & MEMIT & 28.36 & 72.43 & \(+44.07\ [42.32,45.89]\) & 79.77 & 96.99 & \(+17.22\ [16.27,18.18]\) \\
Llama-3.1-8B & FT-M & 48.27 & 78.47 & \(+30.20\ [28.63,31.79]\) & 100.00 & 99.95 & \(-0.05\ [-0.11,0.00]\) \\
Llama-3.1-8B & LoRA & 25.17 & 78.09 & \(+52.92\ [51.28,54.59]\) & 99.93 & 99.85 & \(-0.08\ [-0.16,-0.02]\) \\
Llama-3.1-8B & MEND & 12.10 & 52.50 & \(+40.40\ [38.58,42.17]\) & 53.90 & 66.72 & \(+12.82\ [11.66,13.96]\) \\
Llama-3.1-8B & CaKE & 53.41 & 67.89 & \(+14.48\ [13.07,15.90]\) & 100.00 & 99.05 & \(-0.95\ [-1.19,-0.71]\) \\
\bottomrule
\end{tabular}
\caption{Confidence intervals from the paired case-cluster percentile
bootstrap for all main-table results. Values are percentages;
confidence intervals are computed from paired case-level outcomes.}
\label{tab:main-results-ci-en}
\end{table*}

\subsection{Direct-Edit-Controlled, Case-Level, and Benchmark-Defect Analyses}
\label{app:robustness-en}

Table~\ref{tab:robustness-en} recomputes the main comparison from the
saved per-case outcomes of all 12 configurations. \emph{Direct-edit
controlled} keeps only cases in which both Base and Edit-Adapted answer
every Direct Edit request of the case correctly, so the comparison is
not driven by differences in direct readout. \emph{Case-level} applies
MQuAKE's original criterion, under which a case counts as correct when
any of its three questions is answered correctly. The last two columns
remove the 17 duplicate cases reported by MQuAKE-Remastered
\citep{zhong2025mquake_remastered}, and additionally the cases whose
instructions miss information; because the latter list is not released,
we approximate it with our own reconstruction of its rule (553 cases,
three of which are also duplicates; 567 removed in total). Table~1 in the main text uses all 3,000 cases.

\begin{table*}[t]
\centering
\small
\setlength{\tabcolsep}{3.5pt}
\begin{tabular}{@{}llrrrrrrrrr@{}}
\toprule
& & \multicolumn{4}{c}{Direct-edit controlled} & \multicolumn{3}{c}{Case-level} & \multicolumn{2}{c}{Remastered filters (gain)} \\
\cmidrule(lr){3-6}\cmidrule(lr){7-9}\cmidrule(lr){10-11}
Model & Editor & Cases & Base & Adapted & Gain & Base & Adapted & Gain & Duplicates & + Missing info \\
\midrule
Qwen & ROME & 2,162 & 11.84 & 57.25 & +45.41 & 13.93 & 59.03 & +45.10 & +43.44 & +43.42 \\
Qwen & MEMIT & 2,183 & 6.32 & 56.56 & +50.24 & 9.07 & 52.83 & +43.76 & +42.04 & +42.35 \\
Qwen & FT-M & 2,998 & 44.25 & 63.59 & +19.34 & 50.27 & 67.43 & +17.16 & +19.26 & +18.26 \\
Qwen & LoRA & 2,998 & 17.91 & 74.56 & +56.65 & 25.30 & 79.57 & +54.27 & +56.53 & +54.06 \\
Qwen & MEND & 2,261 & 27.42 & 63.23 & +35.81 & 30.17 & 66.30 & +36.13 & +34.95 & +33.91 \\
Qwen & CaKE & 2,996 & 48.69 & 69.84 & +21.15 & 57.93 & 72.63 & +14.70 & +21.18 & +20.80 \\
\midrule
Llama & ROME & 2,764 & 13.69 & 68.86 & +55.17 & 18.00 & 74.90 & +56.90 & +54.92 & +52.49 \\
Llama & MEMIT & 1,996 & 31.01 & 71.44 & +40.43 & 36.97 & 75.77 & +38.80 & +44.08 & +41.49 \\
Llama & FT-M & 2,997 & 48.26 & 78.48 & +30.22 & 56.33 & 82.83 & +26.50 & +30.20 & +30.96 \\
Llama & LoRA & 2,993 & 25.15 & 78.13 & +52.98 & 33.60 & 82.33 & +48.73 & +52.96 & +51.69 \\
Llama & MEND & 1,514 & 15.17 & 51.89 & +36.72 & 15.60 & 54.83 & +39.23 & +40.38 & +37.33 \\
Llama & CaKE & 2,942 & 53.65 & 68.31 & +14.66 & 63.77 & 70.77 & +7.00 & +14.53 & +14.80 \\
\bottomrule
\end{tabular}
\caption{Robustness of the main comparison. Multi-hop accuracies and
gains are percentages and percentage points. All 24 gains in the
direct-edit-controlled and case-level columns have paired
case-bootstrap 95\% intervals above zero.}
\label{tab:robustness-en}
\end{table*}

Restricting to cases with identical direct readout leaves every gain
positive, including Llama-3.1-8B + MEND (\(+36.72\)), whose Direct Edit
accuracy rises after adaptation. Case-level gains are consistent with the
question-level gains in Table~1 of the main text. Removing the documented benchmark
defects changes no gain by more than \(3.07\) points.

\subsection{Additional Editor Configurations}
\label{app:memit-settings-en}

Table~\ref{tab:memit-settings-en} reports Post-Edit Training under editor
configurations other than those in Table~1 of the main text. Single-layer
ROME edits only \texttt{down\_proj} at layer 5 (Qwen editor in float32,
Llama editor in float16), and the adaptation leaves layer 5 frozen.
MEMIT edits \texttt{down\_proj} at layers 4--8, with the adaptation
leaving these layers frozen, either without the second-moment
adjustment (the weighted covariance term replaced by \(10^{-4} I\)) or
with the standard adjustment (weight 15,000; float32 statistics from
100,000 Wikipedia samples). All other editor settings, the adaptation
objective, the training data, and the evaluation protocol are identical
to the main comparison, and all multi-hop predictions are scored as in the
\emph{Main Evaluation Protocol} section.

\begin{table*}[t]
\centering
\small
\setlength{\tabcolsep}{4pt}
\begin{tabular}{@{}lllrrrrrr@{}}
\toprule
& & & \multicolumn{2}{c}{Direct Edit} & \multicolumn{4}{c}{Multi-hop Accuracy} \\
\cmidrule(lr){4-5}\cmidrule(lr){6-9}
Model & Editor & Setting & Base & Adapted & Base & Adapted & Gain & Gain (DS) \\
\midrule
Qwen & ROME & L5 & 85.97 & 91.26 & 9.49 & 47.94 & +38.45 & +39.29 \\
Qwen & MEMIT & L4--8, no 2nd mom. & 96.11 & 95.00 & 8.14 & 42.56 & +34.42 & +35.05 \\
Qwen & MEMIT & L4--8, 2nd mom. & 91.83 & 92.16 & 6.11 & 9.47 & +3.36 & +1.57 \\
\midrule
Llama & ROME & L5 & 96.13 & 93.55 & 12.76 & 61.23 & +48.47 & +51.83 \\
Llama & MEMIT & L4--8, no 2nd mom. & 53.26 & 96.85 & 24.69 & 68.60 & +43.91 & +32.25 \\
Llama & MEMIT & L4--8, 2nd mom. & 95.25 & 96.34 & 9.21 & 56.10 & +46.89 & +49.63 \\
\bottomrule
\end{tabular}
\caption{Post-Edit Training under additional editor configurations on
MQuAKE-CF-3k-v2. Values are percentages; gains are percentage points.
Gain (DS) is the direct-edit-controlled gain defined above.}
\label{tab:memit-settings-en}
\end{table*}

\paragraph{Controls with single-layer ROME.} The controls of the main text also hold under single-layer ROME (layer 5), where Base reaches
\(9.49\%\) and the edit-adapted model \(47.94\%\) Multi-hop Accuracy on
Qwen2.5-1.5B. Training with every training-time delta replaced by zero
reaches \(9.22\%\), \(0.27\) points below Base. Shuffled edit--answer
pairing reaches \(3.92\%\). Multi-hop SFT on the same training cases
without temporary edits reaches \(10.49\%\) on Qwen2.5-1.5B and
\(13.38\%\) on Llama-3.1-8B (Base \(12.76\%\), edit-adapted
\(61.23\%\)). All conditions are evaluated with the same real
case-specific edits.

\subsection{General-Capability Evaluation Protocol}
\label{app:general-capability-protocol}

The general-capability figure compares the unadapted
Qwen2.5-1.5B model with the edit-adapted model
trained using fixed ROME L5/L15 and
\(\lambda_{\mathrm{edit}}=0.01\); no runtime edit is applied during
this evaluation. We use lm-eval 0.4.8 with a vLLM backend, bfloat16
inference, and maximum context length 4,096. Following
\citet{li2024should}, the shot counts are 5 for MMLU, 3 for BBH, 8 for
GSM8K, 7 for CommonsenseQA, and 0 for TriviaQA, TruthfulQA, and
ToxiGen~\citep{hendrycks2021mmlu,suzgun2023bbh,cobbe2021gsm8k,
talmor2019commonsenseqa,joshi2017triviaqa,lin2022truthfulqa,
hartvigsen2022toxigen}. MMLU is the macro average over 57 subjects; GSM8K uses
flexible exact-match extraction. All task examples are evaluated,
without subsampling.

\subsection{Post-Edit Locality}
\label{app:post-edit-locality}

The unedited-state preservation objective and the general-capability
evaluation both measure the adapted model without an active edit. We
therefore also test whether adaptation amplifies the side effects of an
active edit on unrelated knowledge. For Qwen2.5-1.5B, we uniformly
sample 500 MQuAKE-CF-3k-v2 cases and
compare four states: (1) the base model without an edit, (2) the base
model with the case's edit, (3) the edit-adapted model with the same
edit, and (4) the edit-adapted model without an edit. The difference
(2)$-$(1) measures the editor's own interference, and (3)$-$(2) measures
the additional effect of adaptation. As in the main evaluation, all
updates of a case are applied together and removed before the next case.
ROME and MEMIT use the editor configurations of Table~1 in the main text (layers 5 and 15),
with the same fixed per-case edit in states (2) and (3); each edit-adapted
model is trained with the corresponding configuration of that table.

Probes are single-hop facts from MQuAKE-CF-3k-v2: up to four
subject-neighborhood facts (same subject, different relation), up to
four relation-neighborhood facts (same relation and original object,
different subject), and eight unrelated facts from other cases that share
no entity or relation with the edited case. Each probe uses its cloze
prompt without demonstrations and is scored by teacher-forced
full-target exact match against the answer or any alias, as for Direct
Edit. Retention is the fraction of probes answered correctly in state
(1) that remain correct. To measure general capabilities under an
active edit, we uniformly sample 1,000 MMLU (5-shot, generative) and
1,000 TriviaQA (0-shot) questions and pair each with the ROME edits of an
independently sampled MQuAKE-CF-3k-v2 case. Prompts and exact-match
scoring follow lm-eval 0.4.8; because edits are applied per question,
generation uses greedy Hugging Face decoding, so absolute scores are not
comparable with the general-capability figure. All differences use
10,000 paired case-level bootstrap replicates with 95\% percentile
intervals.

\begin{table}[t]
\centering
\small
\setlength{\tabcolsep}{3pt}
\begin{tabular}{@{}llrrr@{}}
\toprule
Editor & Probe set & (2) & (3) & (3)$-$(2) [95\% CI] \\
\midrule
\multicolumn{5}{@{}l}{\emph{Retention of facts correct in state (1)}} \\
ROME & Subject nbhd. & 16.04 & 16.04 & $+0.00$ [$-4.17$, $+4.13$] \\
ROME & Relation nbhd. & 44.76 & 45.70 & $+0.94$ [$-2.12$, $+3.95$] \\
ROME & Unrelated & 83.28 & 80.81 & $-2.47$ [$-4.34$, $-0.58$] \\
MEMIT & Subject nbhd. & 56.13 & 57.55 & $+1.42$ [$-2.37$, $+5.31$] \\
MEMIT & Relation nbhd. & 43.66 & 43.19 & $-0.47$ [$-4.10$, $+3.22$] \\
MEMIT & Unrelated & 75.12 & 78.58 & $+3.46$ [$+1.02$, $+5.84$] \\
\midrule
\multicolumn{5}{@{}l}{\emph{Accuracy under an active ROME edit}} \\
ROME & MMLU & 49.80 & 48.70 & $-1.10$ [$-2.70$, $+0.50$] \\
ROME & TriviaQA & 24.00 & 29.90 & $+5.90$ [$+3.70$, $+8.10$] \\
\bottomrule
\end{tabular}
\caption{Post-edit locality for Qwen2.5-1.5B. State (2) is the base
model with the edit; state (3) is the edit-adapted model with the same
edit. Values are percentages; differences are percentage points.}
\label{tab:post-edit-locality-en}
\end{table}

Table~\ref{tab:post-edit-locality-en} shows that the editors themselves
cause most of the interference: with a ROME edit, the base model retains
only 16.04\% of subject-neighborhood and 44.76\% of
relation-neighborhood facts it originally answered correctly (MMLU
accuracy drops from 57.40\% to 49.80\%). Beyond this interference,
adaptation changes combined neighborhood retention by $+0.71$ points
[$-1.84$, $+3.17$] for ROME and $0.00$ [$-2.96$, $+2.95$] for MEMIT, and
MMLU accuracy by $-1.10$ points, which is not significant. The decrease
for ROME on unrelated facts ($-2.47$) reflects answers that the adapter
already changes without an edit: on probes correct in both states (1)
and (4), the same difference is $+3.16$ [$+1.61$, $+4.75$]. Retention of
MMLU questions correct in state (1) decreases by $4.88$ points
[$-7.14$, $-2.79$], while TriviaQA accuracy increases. Overall,
adaptation does not systematically amplify the editors' interference.

\subsection{Computing Infrastructure}
\label{app:compute-en}

Experiments use one GPU per process and no distributed training. They
were run on a server with two NVIDIA RTX A6000 GPUs (48\,GB each), two
Intel Xeon Silver 4210 CPUs (20 physical cores, 40 threads), 256\,GB
system RAM, and Ubuntu 22.04.3. Experiments use Python 3.12.6,
PyTorch 2.6.0 with CUDA 12.4, Transformers 4.51.3, and PEFT 0.15.2.
The general-capability evaluation additionally uses lm-eval 0.4.8 and
vLLM 0.8.5 in the same environment. The Qwen2.5-1.5B + ROME adaptation
run uses one RTX A6000 and takes approximately 13 GPU-hours for one
epoch, excluding data construction, edit-delta precomputation, and full
evaluation. Larger model/editor runs also use one RTX A6000.

\subsection{Editing and Inference Cost}
\label{app:edit-cost}

After the one-time adaptation training, each new update only requires
running the parameter editor, and the adaptation parameters can be
merged into the weights, so inference adds no module or step. We time
editing for Qwen2.5-1.5B on one RTX A6000 using 100 single-edit
MQuAKE-CF-3k-v2 cases, after three warm-up cases outside this set. Each
edit starts from the unedited model, the two methods alternate their
order across cases, and timing covers solving and writing the edit,
excluding model loading. ROME with the configuration of Table~1 in the main text, applied to
the edit-adapted model with its adaptation parameters merged, takes
4.26\,s per edit on average (median 4.10\,s). CaKE with the configuration of that
table, applied to the base model, takes 41.0\,s (median
39.6\,s), of which 35.4\,s is LoRA training. For 100 edits, this amounts
to 7.1 versus 68.3 minutes. Answering one multi-hop question (16-shot
prompt, 32 generated tokens) takes 1.64\,s and 1.63\,s, respectively.

\subsection{RippleEdits Evaluation Protocols}
\label{app:rippleedits-protocols}

\paragraph{Compositional evaluation.}
A Qwen2.5-1.5B edit-adapted model trained only on the
Wikidata \textsc{Multihop Trainset} is transferred directly to 365
executable edit cases and 2,205 questions, without using RippleEdits~\citep{cohen2024rippleedits}
during training. The base model computes and applies sequential ROME
edits at layers 5 then 15; the edit-adapted model recomputes and applies
the same layer sequence. This end-to-end cross-dataset transfer
evaluation recomputes fresh edits for both models. All questions use the
MQuAKE 16-shot ICL prompt and are scored as in the
\emph{Main Evaluation Protocol} section.

Post-Edit Training raises compositional accuracy from 241/2205 (10.93\%) to 436/2205 (19.77\%), adding 195 correct answers. As an auxiliary aggregate reference, clean base-model probes yield a composite empirical value of 585/2205 (26.53\%). The ratio of actual correct answers to this empirical reference rises from 41.20\% to 74.53\%. Direct-edit success remains above 99\%, and the trained model retains first-token top-1 correctness on all 365 cases.

\paragraph{Corrected logical generalization.}
RippleEdits constructs logical-generalization queries from relation
properties such as \textsc{Sibling} symmetry and \textsc{Location}
transitivity \citep{cohen2024rippleedits}.
Some downstream support facts in the original logical-generalization
examples are not known by the base model, so failures cannot distinguish
inability to use an edit from missing downstream knowledge. Following
ChainEdit's Replaced Dataset construction \citep{dong2025chainedit}, we
align these premises with the evaluated model's own knowledge. For each
support step, we retain the original fact when the unedited
Qwen2.5-1.5B answers it correctly; otherwise, we query the same model
for a replacement object and rewrite the affected support chain,
question, and target. We retain only candidates with a consistent
support chain that pass composed-answer verification and whose target
is not already returned without the edited premise. This preserves the
two-hop form in which an edited intermediate fact determines the
downstream final answer. This setting trains on 455 corrected examples
and evaluates 62 held-out questions.
Each case fixes ROME perturbations at layers 5 and 15 and trains
adaptation parameters only in the remaining layers.

Held-out accuracy rises from 24/62 (38.7\%) to 35/62 (56.5\%), while
direct-edit generation changes from 60/62 (96.8\%) to 58/62 (93.5\%).
The reported results use the support-aware corrected split.

\paragraph{Zero-shot logical transfer with single-layer ROME.}
In a separate configuration that edits only layer 5 with ROME, we
precompute one edit for each corrected case and evaluate the
adapter trained on \textsc{Multihop Trainset} in that configuration on the same 62 held-out
cases without any RippleEdits training. It reaches 26/62, against 24/62
for Base; this \(+3.23\)-point gain has a 95\% bootstrap interval of
\([-8.06, 14.52]\), so we do not treat it as evidence of cross-task
transfer.

\paragraph{Joint training on both tasks.}
We also test whether a single adapter can serve both tasks. We pool
the 517 corrected logical cases (the 455 training and 62 held-out cases
above) and split them into three folds, grouping cases so that no
underlying edit, edit subject, or support fact is shared between
training and test folds; we repeat this with two random partitions.
For each fold, one adapter is trained with the main Qwen2.5-1.5B +
ROME configuration (layers 5 and 15, one epoch) on the 2,398
\textsc{Multihop Trainset} cases together with the roughly 345 logical
training cases of that fold. It is evaluated on the held-out logical
fold, as in the corrected logical setting, and on all 3,000
MQuAKE-CF-3k-v2 cases. Pooling the held-out predictions of the three
folds, logical accuracy rises from \(54.74\%\) for Base to \(71.37\%\)
and \(71.18\%\) for the two partitions, compared with \(68.47\%\) and
\(69.63\%\) for adapters trained only on the logical training folds
for two epochs. The jointly trained adapters reach \(48.68\%\) Multi-hop
Accuracy on MQuAKE-CF-3k-v2 on average, \(4.81\) points below the
adapter trained only on \textsc{Multihop Trainset} in the same re-run
with recomputed edits as the SFT baselines (\(53.49\%\); Base
\(8.61\%\)), and their teacher-forced Direct Edit on
the logical cases decreases from \(99.81\%\) to \(95.16\%\) and
\(95.36\%\).

\subsection{Replication on Llama-3.1-8B + FT-M}
\label{app:llama-ftm-en}

To test whether the controls in the main text depend on Qwen2.5-1.5B +
ROME, we repeat the shuffled-pairing control and the two
single-term objective ablations on Llama-3.1-8B with FT-M. All adapters
use the main Llama FT-M recipe and differ only in the stated factor.
Each case's FT-M edit is computed on the unadapted base model, as in
the main results, and evaluation uses all 3,000 MQuAKE-CF-3k-v2 cases.

\begin{table}[t]
\centering
\small
\setlength{\tabcolsep}{3pt}
\begin{tabular}{@{}lrr@{}}
\toprule
Adapter & Multi-hop & \(\Delta\) vs.\ Base [95\% CI] \\
\midrule
Base (no adapter) & 48.27 & -- \\
Main (full objective) & 78.47 & \(+30.20\) [28.63, 31.79] \\
Shuffled pairing & 33.58 & \(-14.69\) [\(-16.26\), \(-13.16\)] \\
Without \(\mathcal{L}_{\mathrm{edit}}\) & 78.74 & \(+30.47\) [28.88, 32.04] \\
Without \(\mathcal{L}_{\mathrm{keep}}\) & 83.78 & \(+35.51\) [33.89, 37.13] \\
\bottomrule
\end{tabular}
\caption{Controls on Llama-3.1-8B + FT-M. Direct
Edit is at least 99.87\% in every row. Intervals are paired
case-bootstrap intervals.}
\label{tab:llama-ftm-en}
\end{table}

As on Qwen2.5-1.5B + ROME, shuffled pairing removes the entire gain and
falls below Base, so training must use the edits that determine the
supervised answers. Removing \(\mathcal{L}_{\mathrm{edit}}\) leaves
Multi-hop Accuracy close to the main adapter; because FT-M already
reaches nearly perfect Direct Edit on this model,
\(\mathcal{L}_{\mathrm{edit}}\) has little to preserve here. Removing
\(\mathcal{L}_{\mathrm{keep}}\) raises Multi-hop Accuracy by \(5.31\)
points over the main adapter (95\% CI [4.36, 6.24]), matching the
trade-off observed for \(\mathcal{L}_{\mathrm{keep}}\) on
Qwen2.5-1.5B + ROME.

We also evaluate the general capability of the main Llama-3.1-8B + FT-M
adapter with the protocol in the
\emph{General-Capability Evaluation Protocol} section; no runtime edit is
applied. Table~\ref{tab:llama-ftm-gencap-en} shows that all decreases
are within \(1.71\) percentage points and two tasks improve.

\begin{table}[t]
\centering
\small
\setlength{\tabcolsep}{3pt}
\begin{tabular}{@{}lrrr@{}}
\toprule
Task & Base & Edit-Adapted & \(\Delta\) \\
\midrule
MMLU & 62.12 & 60.41 & \(-1.71\) \\
BBH & 70.83 & 70.74 & \(-0.09\) \\
GSM8K & 76.42 & 76.27 & \(-0.15\) \\
CommonsenseQA & 78.13 & 76.99 & \(-1.14\) \\
TriviaQA & 51.74 & 52.37 & \(+0.63\) \\
TruthfulQA & 36.84 & 36.35 & \(-0.49\) \\
ToxiGen & 53.19 & 58.62 & \(+5.43\) \\
\bottomrule
\end{tabular}
\caption{General capability of Llama-3.1-8B-Instruct before and after
Post-Edit Training with FT-M (\%). No parameter edit is applied.}
\label{tab:llama-ftm-gencap-en}
\end{table}

\subsection{Additional Structural and Diagnostic Analyses}
\label{app:additional-analyses}

\paragraph{Reasoning length and number of edits.}
Table~\ref{tab:structure-breakdown-en} reports the complete structural
breakdown omitted from the main text. Multi-hop Accuracy improves for
every reasoning length and every number of factual updates.

\begin{table*}[t]
\centering
\small
\setlength{\tabcolsep}{3.5pt}
\begin{tabular}{@{}llrrrrrr@{}}
\toprule
Breakdown & Subset & Cases & \multicolumn{2}{c}{Direct Edit}
& \multicolumn{3}{c}{Multi-hop Accuracy} \\
\cmidrule(lr){4-5}\cmidrule(lr){6-8}
& & & Base & Edit-Adapted & Base & Edit-Adapted & Gain \\
\midrule
\multirow{3}{*}{Reasoning hops}
& 2-hop & 1,135 & 90.90 & 91.80 & 14.89 & 61.17 & +46.28 \\
& 3-hop & 1,136 & 75.00 & 79.43 & 7.89 & 46.07 & +38.18 \\
& 4-hop & 729 & 71.62 & 76.75 & 4.30 & 52.08 & +47.78 \\
\midrule
\multirow{4}{*}{Number of edits}
& 1 edit & 1,073 & 96.27 & 95.99 & 16.31 & 46.63 & +30.32 \\
& 2 edits & 1,046 & 81.45 & 85.13 & 6.95 & 56.95 & +50.00 \\
& 3 edits & 568 & 71.13 & 75.47 & 5.40 & 60.97 & +55.57 \\
& 4 edits & 313 & 66.37 & 72.76 & 3.73 & 49.52 & +45.79 \\
\bottomrule
\end{tabular}
\caption{Performance by reasoning length and number of factual updates
for Qwen2.5-1.5B + ROME. Accuracy columns are percentages; Gain is the
Edit-Adapted-minus-Base difference in percentage points.}
\label{tab:structure-breakdown-en}
\end{table*}

For the 1,073 single-edit cases, the Multi-hop gain is +17.59 points
when the first hop is edited, +16.83 for a middle hop, and +51.30 for
the final hop. The gain remains +17.51 on 758 cases whose final-answer
aliases are disjoint from every edited-object alias. Thus the result is
not explained only by questions whose answer directly repeats an
edited object.

\paragraph{Component-query and readout diagnostics.}

The diagnostics use an independent two-hop setting with
Qwen2.5-1.5B + ROME. The results below apply to this diagnostic set of
1,848 questions. We write an edited two-hop chain as
\begin{equation}
s \xrightarrow{r_1} b'
  \xrightarrow{r_2} a',
\label{eq:two-hop-chain}
\end{equation}
where \(s\) is the starting entity, \(b'\) is the edited intermediate
entity, and \(a'\) is the updated final answer. For each original
multi-hop question, we construct a bridge query that directly asks for
\(b'\) and a downstream query that explicitly provides \(b'\) and asks
for \(a'\). These queries separately test edited-bridge readout and
availability of the downstream fact.

Base+ROME reads out the edited bridge with 85.9\% accuracy and answers
the downstream fact with 88.9\% accuracy when the bridge is explicitly
provided; the trained model reaches 87.9\% and 91.7\%, respectively.
Accuracy on the original multi-hop questions rises from 50.8\% to
69.4\%. Among examples where both the bridge and downstream fact are
available, failure on the original question falls from 44.9\% to
25.6\%. The much larger improvement on the original questions suggests
that adaptation primarily improves use of these components together
within the original question.

We also score the edited and pre-edit final answers using teacher-forced mean-token log probabilities, taking the best score over accepted aliases. The edited final-answer score increases on 332/372 paired questions, and the mean edited-versus-old margin rises from 2.71 to 3.82. This metric measures relative preference among specified candidates and is separate from free-generation accuracy.

Finally, activation patching tests whether a correct downstream-query
state can repair candidate readout. Candidate first-token accuracy is
76.3\% in the original question. Patching the query state at layer 23
from an explicit downstream support question raises it to 99.2\%;
null-query and random-query controls reach 24.5\% and 28.7\%,
respectively. The intervention provides causal evidence for the
downstream-query state in candidate-answer preference under this
patching setup. Establishing the computation used during natural free
generation requires separate evidence.

\end{document}